\pdfoutput=1
\documentclass[10pt,twocolumn,letterpaper]{article}

\usepackage[pagenumbers]{cvpr}
\usepackage{cuted}

\usepackage{currfile}

\usepackage{caption}

\usepackage{booktabs}

\usepackage{capt-of}
\usepackage{listings}
\usepackage{array}
\renewcommand{\dbltopfraction}{0.85}

\definecolor{blockcolor}{HTML}{1F6FA8}
\usepackage{needspace}

\definecolor{cvprblue}{rgb}{0.21,0.49,0.74}
\usepackage[pagebackref,breaklinks,colorlinks,allcolors=cvprblue]{hyperref}

\def\confName{arXiv}
\def\confYear{2026}

\title{How Little Does a Frozen Video Generator Need to Reconstruct a Real
Video?\\ An Agentic Method for Video Inversion}

\author{\begin{tabular}[t]{@{}c@{}}
Anne Harrington\textsuperscript{1} \qquad A. Sophia Koepke\textsuperscript{1,2,3} \qquad Alexei A. Efros\textsuperscript{1}\\[4pt]
{\normalsize \textsuperscript{1}UC Berkeley \qquad \textsuperscript{2}University of T\"ubingen, T\"ubingen AI Center \qquad \textsuperscript{3}TU Munich, MCML}
\end{tabular}%
}

\begin{document}
\twocolumn[{%
\renewcommand\twocolumn[1][]{#1}%
\maketitle
\vspace{-1.5em}
\begin{center}
  \includegraphics[width=\linewidth]{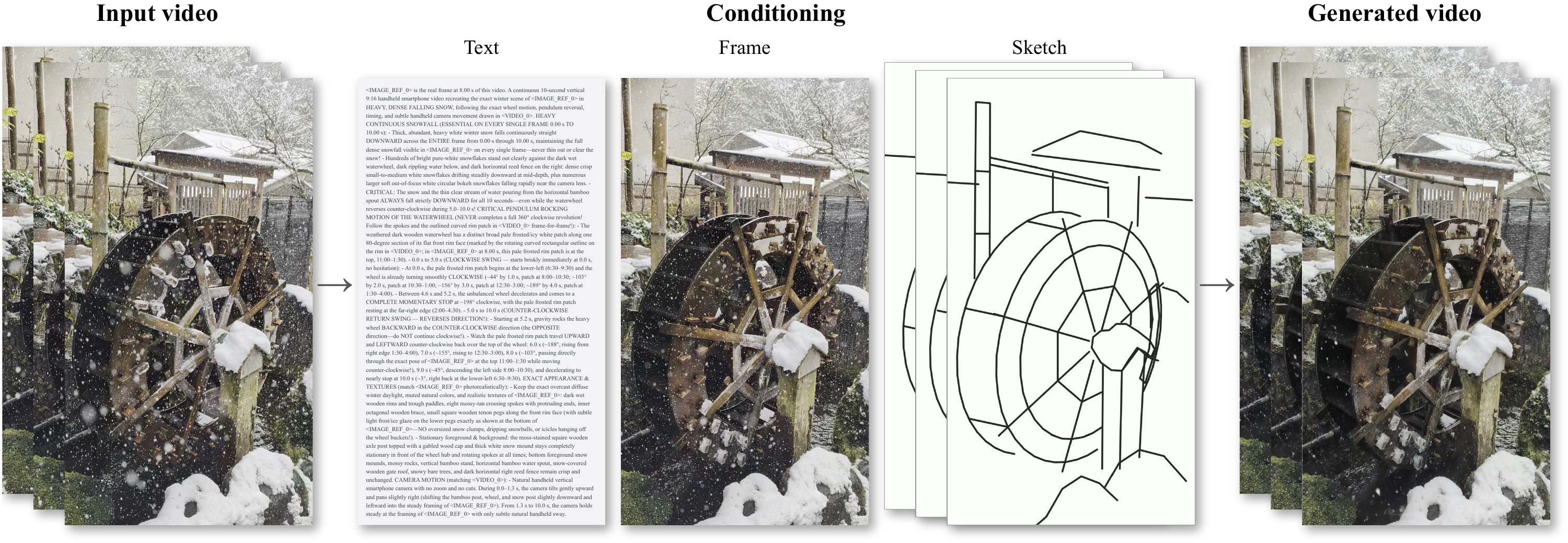}
  \captionof{figure}{\textbf{An agent (Gemini 4 Neon) watches a real video (left) and writes conditioning inputs (middle) for a frozen video generator (Gemini Omni 1.2 Flash): a text prompt, one frame that it selects from the video, and a sketch written as code.}
  From these inputs alone, the generator reconstructs the video (right), here a water wheel, shown at 5\,s. In the prompt, \texttt{<VIDEO\_0>} is the sketch.
  }
  \label{fig:teaser}
\end{center}
}]

\begin{abstract}
We propose a simple agentic method for reconstructing real videos with a frozen video generation model. 
Given an input video, the agent proposes conditioning signals (a text prompt, a video frame, a sketch) for the video model, and then iteratively revises them by comparing the generated video with the real one. On both public and private videos, we show that a text prompt alone is enough to recover coarse scene structure. Adding a selected frame improves appearance the most, and adding a compact sketch for each frame captures motion more closely. Our agent also recovers outcomes of physics experiments from the Physics-IQ benchmark.
Finally, we show that this conditioning is compact enough to serve as a lossy video compression scheme. At low bitrates we show comparable quality to standard video codecs when judged by humans, without blurring artifacts. Together, these results suggest that much of our visual world is already inside video models, and that an agent can draw it out with only a small amount of conditioning.
\end{abstract}
{\renewcommand{\thefootnote}{}\footnotetext{\hspace*{-1.8em}
Contact: \href{mailto:anneko@berkeley.edu}{anneko@berkeley.edu}\\
Project page: \href{https://anneharrington.github.io/agent-video-reconstruct/}{anneharrington.github.io/agent-video-reconstruct}\\
  Code: \href{https://github.com/anneharrington/agent-video-reconstruct}{github.com/anneharrington/agent-video-reconstruct}}
  }

\newpage

\section{Introduction}
\label{sec:intro}

\begin{figure*}[t]
  \centering
  \includegraphics[width=\linewidth]{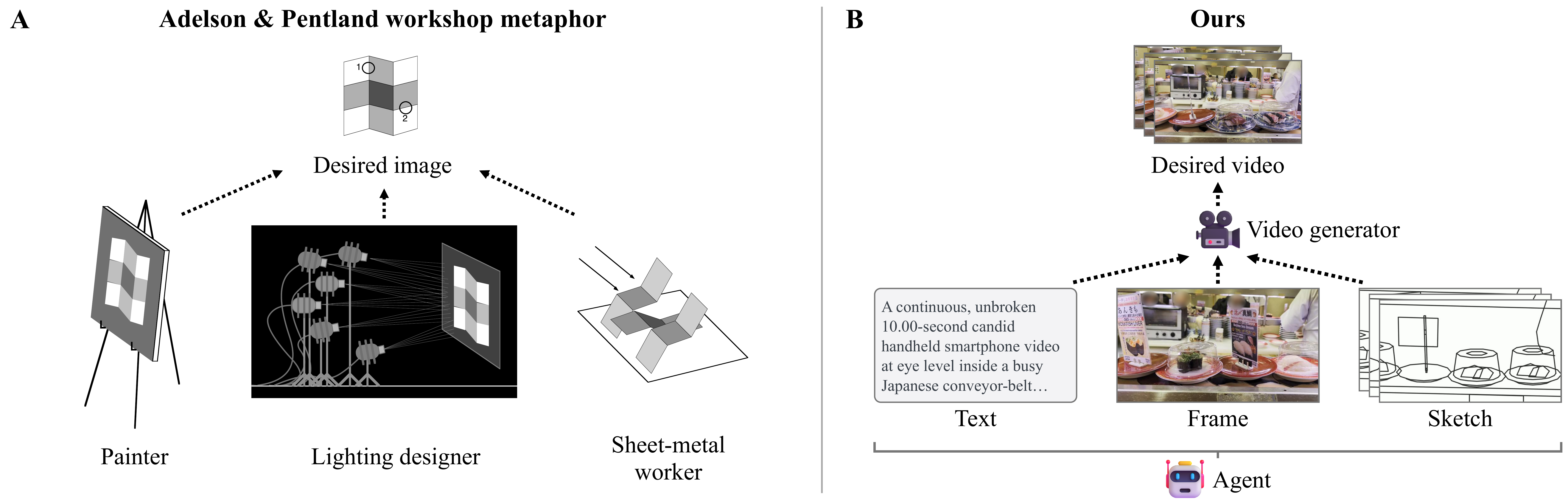}
  \caption{\textbf{The workshop metaphor from Adelson and Pentland~\cite{adelson1996shading} compared to our method.} A: the painter, lighting designer and sheet-metal worker can each build a scene that reproduces a desired image, with paint, light or bent metal.
  B: In our setting, an agent describes a desired video with text, a selected frame and a sketch, and a video generation model reconstructs the desired video from them.}
  \label{fig:workshop}
  \vspace{-0.5em}
\end{figure*}

Contemporary video generation models can produce extremely realistic videos given only a little bit of conditioning (e.g. a text prompt, or a few video frames).  But it has not been well established whether these models are actually capturing the full richness of our visual world or just mode-collapsing onto a few common visual tropes.  That is, how good are these video generators at reconstructing arbitrary {\em existing} videos (especially ones not seen during training)?  Of course, with large enough injection of extra entropy into the model -- e.g.\ by conditioning on every other frame or optimizing the high-dimensional input noise throughout the video -- it should be possible to ``reconstruct'' anything.  What we want to know is if a high-quality video reconstruction can be obtained with only a very small amount of conditioning (low bitrate).  This would indicate that contemporary video generation models provide a good coverage of our world, with exciting implications for downstream tasks such as video compression.     

In this work, we try to find the minimal amount of conditioning for video generative models in order to reconstruct a novel real video.  But what is the best type of compact conditioning to explain the billions of individual pixels contained within a video?  A text prompt? A single frame? A sketch? 
The question is similar to the problem faced by the human visual system: given a scene, it must explain how it could have come about through the combination of geometry, surface albedo, and illumination. 
We are inspired by the seminal 1996 work of Adelson and Pentland~\cite{adelson1996shading}, who describe this problem using the metaphor of a workshop, where three specialists are each asked to build a scene that reproduces a given image (Figure~\ref{fig:workshop}A).
A painter explains the image using reflectance -- by painting on a canvas. A lighting designer explains the image using illumination -- by projecting light onto a screen. And a sheet-metal worker explains the image using geometry -- by bending metal to match the shading patterns. 
Each approach, or combination of them, offers its own tradeoff between fidelity and cost, and the brain aims to find the most compact explanation.

We treat reconstructing a real video with a generator in an analogous way (Figure~\ref{fig:workshop}B).
If the video generator captures the richness of our visual world, a novel video should already be well represented somewhere within the model, and we only need to find the right combination of simple conditioning signals that allow it to be generated.
Here, we propose to use a multimodal agent to automatically discover the best signal(s) for a given video.
We explore several such conditioning signals, including text, video frames, and sketches.

Prior work suggests that text alone may be enough to reconstruct a video~\cite{huh2024platonic}. Indeed, we find that text does a remarkably good job at conditioning a generator to reconstruct the coarse structure of a video. However, there are still fine-grained details that remain difficult to align with text alone~\cite{koepke2026plato}. For example, the texture of wood and the exact speed at which a wheel turns are more easily captured by an image and a sketch (\cref{fig:teaser}).

Across a subset of the SA-video dataset~\cite{ravi2024sam2} and our own dataset of private video clips, we show that an agent can condition a video generator to reconstruct videos that match appearance and motion under different budgets and types of conditioning. We additionally apply our agentic framework to a subset of Physics-IQ \cite{motamed2025physicsiq}, demonstrating that we can recover correct physics from the video generator.

Using these insights, we finally apply our agentic framework as a lossy compression strategy (\cref{sec:compression}). Treating the agent-written conditioning as a compressed representation of the video, we find that we can reach low bitrates while preserving appearance. 
In a user study, we also show comparable quality to standard codecs at low bitrates.

Reconstructing real videos from so little conditioning, even ones previously unseen,  suggests that much of our visual world is already inside these video generative models.

\section{Related work}
\label{sec:related}

\paragraph{Representing images with language.}
\citet{bahng2025cycle} measure how well a caption describes an image by regenerating it from the caption. They show this can be used as a reward to learn image-text alignment.
\citet{wang2025visuallexicon} build a visual language that encodes images in text token space, keeping details that are difficult to describe in natural language. They train this encoding with a self-supervised objective to generate tokens that can reconstruct images with a frozen text-to-image model. In our work, we take a similar approach for video generative models, using agents instead of self-supervised learning to find inputs that capture high-level semantics as well as finer visual details.

\paragraph{Inversion.}
Our reconstruction task can be viewed as an inversion problem: starting from a target video as the model output, we find the input that produces it.
Prior work studies inversion to text prompts from images ~\cite{wen2023pez,mahajan2024prompting,ren2025arpo} and videos~\cite{jung2026mvip,vibench2026}.
Other methods invert to the generator embeddings or noise, often for editing applications~\cite{mokady2023nulltext,garibi2024renoise,li2024stem}.
Noise itself helps determine which of the many images that match a text prompt is generated, and it can be optimized to make generated images more diverse~\cite{harrington2026never}.
We instead fix the noise and search for a compact conditioning signal that reproduces a target video.

\paragraph{Controllable video generation.}
In addition to text, video models can be conditioned on reference images, depth, pose, and masks~\cite{wan2025wan,jiang2025vace,minimax2026h3}.
Motion can be controlled with sketches at a few frames~\cite{guo2024sparsectrl}, warped noise~\cite{burgert2025gowiththeflow}, 3D tracks~\cite{gu2025das}, or reference videos~\cite{gatti2026morethanoneway}.
Coarse inputs, such as rough images~\cite{meng2022sdedit}, cut-and-drag animations~\cite{singer2026ttm}, and simple 3D renders~\cite{gomez2026c2r}, can also guide generation.
We use similar controls for our reconstruction task.

\paragraph{Rendering agents.}
Prior work has studied agents that write code to build 3D scenes from text~\cite{hu2024scenecraft}, images~\cite{he2026seig,yin2026viga}, and videos~\cite{shen2026fourdcodebench,tang2026bvb}, where the output is the scene representation.
Other work uses code-based renderings directly with a video generator~\cite{chen2026codeworld,wang2026videocoder,liang2026cvm}.
Closest to our work, \citet{li2026avaencoder} encode a film as a graph of structured text and other assets, and use that to regenerate the film. In our work, however, we do not enforce that the agent uses an explicit graph, and we explore rendering strategies beyond explicit 3D such as sketches.

\section{Method}
\label{sec:method}

\subsection{Problem formulation}
Let $x$ be a real video and $G$ a frozen video generator.
Reference-based video models accept a few kinds of inputs including a text prompt, images, and videos that guide the layout and motion of every frame~\cite{wan2025wan,jiang2025vace,gomez2026c2r,liang2026cvm}.
We call what the generator receives its \emph{conditioning}.
Reconstructing $x$ with $G$ is an inversion problem. We look for the conditioning $c$ whose generated video matches $x$:
\begin{equation}
  \hat{x} = G(c) \approx x.
  \label{eq:inversion}
\end{equation}
The conditioning is written by an \emph{agent}, a multimodal language model that can watch a video, write and run code, and call the generator.
In our setting, $c$ can hold three kinds of input: a text prompt $p$, a real frame $x_t$ from a time $t$ that the agent selects, and a sketch written as file $z$ (\cref{sec:representations}).
We render the sketch as a video $V(z)$ before passing it to the video generator as a reference.

\subsection{Agent loop}
We allow the agent to try reconstructing the video with the generator over three rounds, iteratively improving across each (Appendix \cref{fig:method}).
Given the real video $x$, the agent first writes the conditioning $c_1$.
In each round $r$, the video generator produces $\hat{x}_r = G(c_r)$.
The agent then compares $\hat{x}_r$ with $x$, self-judges how well they match, and writes new conditioning $c_{r+1}$ for the next round. After the last round, the agent chooses the round $r^\star$ whose generated video best matches $x$, and we generate a fresh video from $c_{r^\star}$ to evaluate (\cref{sec:setup}).

In principle, we could let the agent run for more rounds, but we find that three rounds are often enough to reach a good solution (Appendix \cref{tab:roundscores}), so we use this as our default.
We limit each run to 45 minutes.
We also give the agent a size limit for the text prompt and drawing together (\cref{sec:appendix-sizes}). Throughout a run, the agent can inspect the full input video, but the video generator receives only the conditioning.
We do not tell the agent the final evaluation metrics. A single agent creates all of the conditioning signals within one harness loop.
The full instructions can be viewed in \cref{sec:appendix-instructions}.

\begin{figure*}[t]
  \centering
  \includegraphics[width=\linewidth]{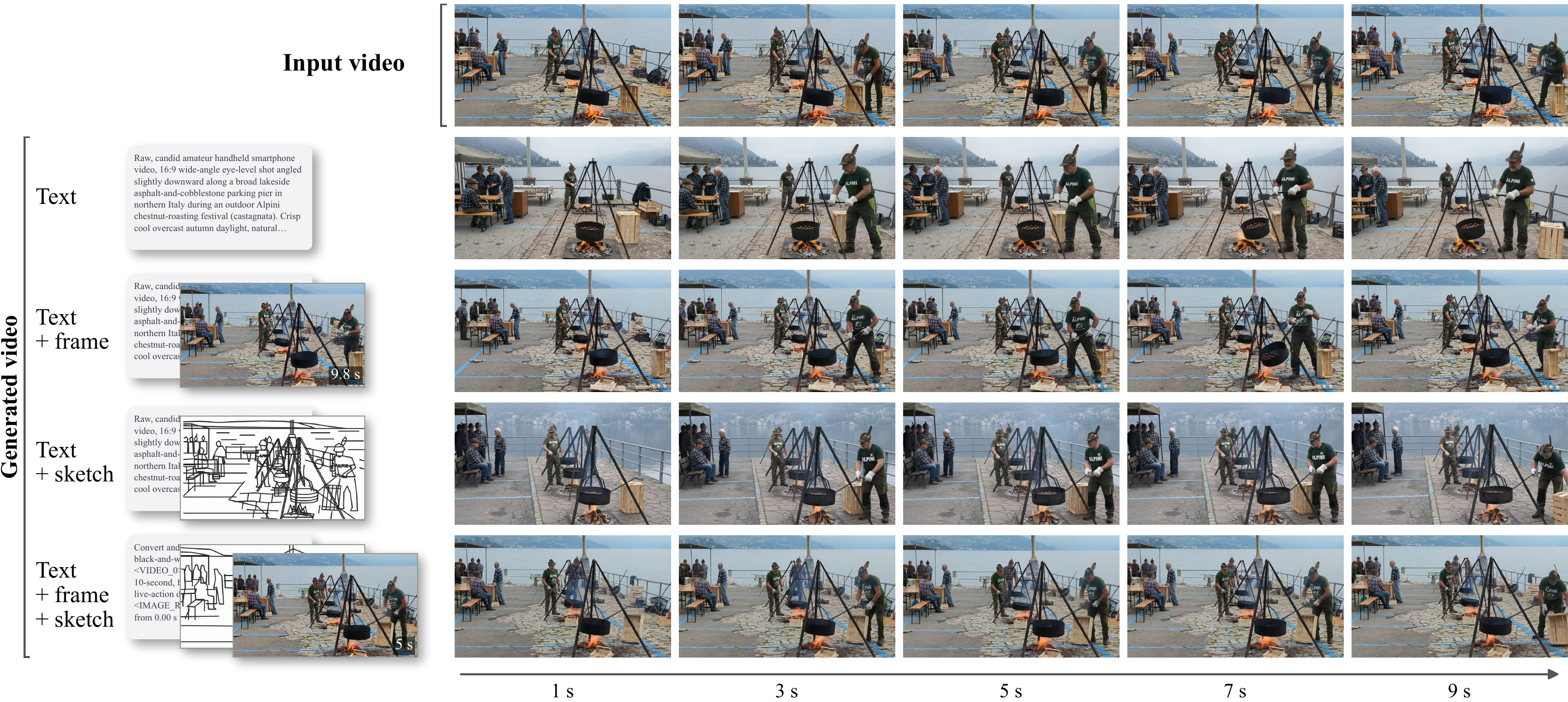}
  \caption{\textbf{Our method using text, text + frame, text + sketch and all three conditioning signals.}
  Top: the input video is one clip from our private set. It shows an Italian festival scene where a man walks in from the right, works a pan, and moves a crate.
  Below: for each set of inputs, the agent's conditioning (left) and the generated video.
  Text alone recovers the general scene, but the people and pans do not quite match the input video.
  Adding a selected frame gets the appearance of the people and the place right.
  With a sketch, the pan is shaken at the right angle at 7s, but appearance is not as close as using a frame.
  Combining all three gives the best result.
  }
  \label{fig:oneinput}
\end{figure*}

\subsection{Conditioning signals}
\label{sec:representations}
\emph{Text.}
The agent writes one text prompt for the generator. \emph{Frame.}
The agent selects one real frame from the clip.
The video model receives this frame as an image, together with its timestamp in the clip. \emph{Sketch.}
We primarily evaluate line drawings, which we call \emph{sketches}. The agent writes a set of lines specified by points at a few key times. 
We consider sketches because a few lines can convey much of a scene's geometry and semantics~\cite{chan2022informative,vinker2022clipasso}.
The agent is free to write its own scripts to draw sketches based on the input video.
Often it chooses to use a standard edge or contour detector to aid its drawing (\cref{sec:appendix-drawings}).
We also try instructing the agent to use 3D instead of lines, writing three.js or Blender scripts (\cref{subsec:drawings}).
To combine conditioning signals, we instruct the agent to use text, a frame, and a sketch all together instead of only one (\cref{sec:appendix-postprocessing}).

\section{Experimental setup}
\label{sec:setup}

\paragraph{Models.}
We use Gemini 4 Neon as our base agent, run at its high reasoning setting in the Antigravity CLI.
For the video generator, we use Gemini Omni 1.2 Flash~\cite{google2026omni12flash}, which we refer to as Omni or Gemini Omni.
We generate each video at $640\times360$ and 24\,fps, or $360\times640$ for portrait clips.

\paragraph{Data.}
\label{sec:data}
\emph{SA-V clips.}
Our main results are on 30 clips from the validation set of SA-video~\cite{ravi2024sam2}, a dataset of everyday videos.
We keep videos that have 10\,s with no scene cuts, no clearly visible faces, and a main moving subject.
After filtering, we draw our 30 clips at random (\cref{sec:appendix-clips}). \emph{Private clips.}
We also run our agentic method on five 10\,s clips that we recorded ourselves, so they are unlikely to be in the training data of the agent or the video model.
We call these our private clips (\cref{sec:appendix-filmed}). \emph{Physics-IQ.}
To test physical understanding, we use 38 scenarios from the Physics-IQ-Verified benchmark~\cite{radsch2026physicsiqverified} (\cref{sec:worldmodeling}). \emph{Long videos.}
To test long reconstruction, we use three clips of about 30\,s: a cable-car ride that we filmed, a horse running across a field~\cite{pexels7030396}, and a walk down a street in Venice~\cite{venkataramanan2024walkingtours} (\cref{sec:longvideos}).

\begin{figure*}[t]
  \centering
  \includegraphics[width=\linewidth]{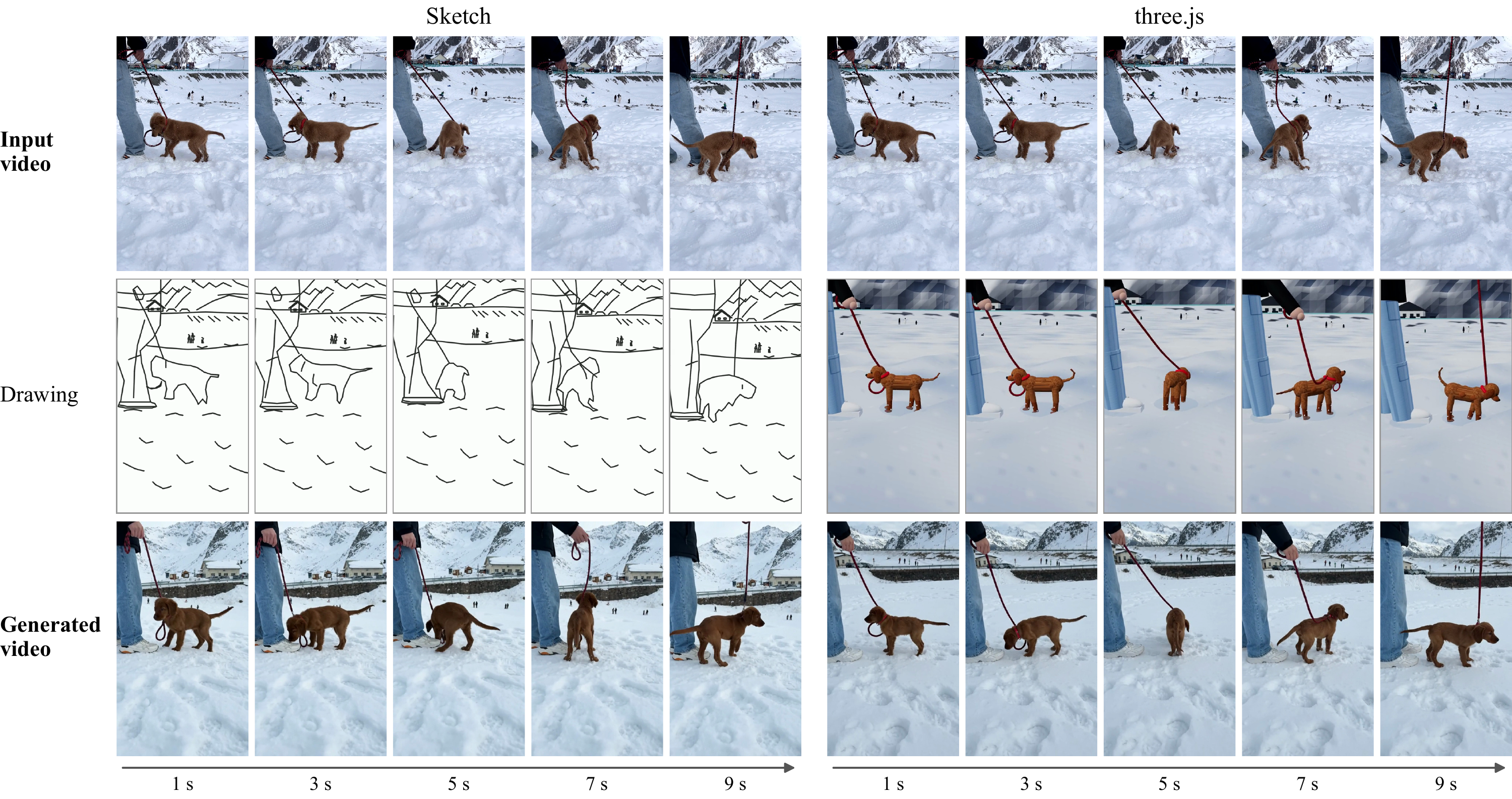}
  \caption{\textbf{Our agentic method can be used with different drawing strategies.}
  The input video (top row) shows a puppy in snow. Left: The agent sketches with lines to condition the video generation. Right: the agent draws a scene in a three.js file.
}
  \label{fig:drawings}
\end{figure*}

\paragraph{Evaluation.}
For appearance, we use three perceptual distances: DreamSim~\cite{fu2023dreamsim}, LPIPS~\cite{zhang2018lpips} and DISTS~\cite{ding2020dists}.
For motion, we estimate the optical flow of both videos with RAFT~\cite{teed2020raft}.
The RAFT flow error is the average distance between the real and generated flow vectors at each pixel.
We also report the temporal optical-flow error (tOF)~\cite{chu2020tecogan}.
For scores, we report the mean over clips and standard error.

\section{Results}
\label{sec:results}

\subsection{Comparing conditioning signals}
We explore how well each type of conditioning on its own (text, frame, sketch) and combined reconstruct an input video (\cref{fig:oneinput}). \Cref{tab:sav} summarizes our findings across 30 SA-V clips. We also report scores for our five private clips in \cref{tab:ownmean} and Appendix \cref{tab:own}. Trends in appearance scores are similar across the two video sets. As an additional reference, we also report scores when Omni receives the real video as input (Appendix \cref{tab:realinput}).

\begin{table}[t]
  \centering
  \caption{\textbf{Mean appearance and motion scores of our method across 30 public clips from SA-V~\cite{ravi2024sam2} and our 5 private clips.} Bold is the best score per column for each set of clips. Lower is better. On public clips, using all three conditioning signals (text+frame+sketch) has the strongest appearance scores. Sketch and text+sketch have the best motion scores.
  Each clip is 10\,s, and $\pm$ is the standard error over the clips. Appendix \Cref{tab:own} gives the scores of each private clip.}
  \label{tab:sav}
  \label{tab:ownmean}
  \footnotesize
  \setlength{\tabcolsep}{2.5pt}
  \begin{tabular}{@{}lcccc@{}}
    \toprule
    & \multicolumn{2}{c}{Appearance} & \multicolumn{2}{c}{Motion} \\
    \cmidrule(lr){2-3} \cmidrule(l){4-5}
    Inputs & DreamSim & LPIPS & RAFT & tOF \\
    \midrule
    \multicolumn{5}{@{}l}{\emph{public}} \\
    Text & 0.271{\tiny${\pm}$0.009} & 0.621{\tiny${\pm}$0.009} & 5.18{\tiny${\pm}$0.86} & 3.62{\tiny${\pm}$0.47} \\
Frame & 0.263{\tiny${\pm}$0.020} & 0.590{\tiny${\pm}$0.017} & 6.20{\tiny${\pm}$0.94} & 3.86{\tiny${\pm}$0.47} \\
Sketch & 0.481{\tiny${\pm}$0.019} & 0.713{\tiny${\pm}$0.015} & 5.02{\tiny${\pm}$0.96} & \textbf{3.25}{\tiny${\pm}$0.46} \\
Text + frame & 0.184{\tiny${\pm}$0.013} & 0.532{\tiny${\pm}$0.020} & 5.42{\tiny${\pm}$0.90} & 3.70{\tiny${\pm}$0.48} \\
Text + sketch & 0.253{\tiny${\pm}$0.010} & 0.582{\tiny${\pm}$0.013} & \textbf{4.70}{\tiny${\pm}$0.87} & 3.27{\tiny${\pm}$0.47} \\
Text + frame + sketch & \textbf{0.159}{\tiny${\pm}$0.014} & \textbf{0.472}{\tiny${\pm}$0.023} & 5.02{\tiny${\pm}$0.97} & 3.37{\tiny${\pm}$0.50} \\
 
    \midrule
    \multicolumn{5}{@{}l}{\emph{private}} \\
    Text & 0.261{\tiny${\pm}$0.019} & 0.611{\tiny${\pm}$0.024} & 4.43{\tiny${\pm}$1.75} & 4.42{\tiny${\pm}$1.56} \\
Frame & 0.211{\tiny${\pm}$0.045} & 0.566{\tiny${\pm}$0.046} & 5.31{\tiny${\pm}$2.40} & 4.56{\tiny${\pm}$1.72} \\
Sketch & 0.378{\tiny${\pm}$0.034} & 0.653{\tiny${\pm}$0.023} & 5.15{\tiny${\pm}$2.49} & 4.74{\tiny${\pm}$1.90} \\
Text + frame & \textbf{0.127}{\tiny${\pm}$0.020} & 0.483{\tiny${\pm}$0.048} & \textbf{3.74}{\tiny${\pm}$1.42} & 3.97{\tiny${\pm}$1.46} \\
Text + sketch & 0.224{\tiny${\pm}$0.016} & 0.575{\tiny${\pm}$0.037} & 3.83{\tiny${\pm}$1.65} & \textbf{3.96}{\tiny${\pm}$1.53} \\
Text + frame + sketch & 0.133{\tiny${\pm}$0.020} & \textbf{0.464}{\tiny${\pm}$0.066} & 4.34{\tiny${\pm}$1.98} & 4.14{\tiny${\pm}$1.59} \\
 
    \bottomrule
  \end{tabular}
\end{table}

\paragraph{Text reconstructs coarse details.}
When using text alone, we observe the agent tries to specify the overall video as much as possible. This includes highly detailed descriptions of appearance, often incorporating time stamps and durations of how long motion or an event lasts, and details about camera and filming conditions.
\cref{fig:oneinput} shows an example clip from an Italian festival. We can see that conditioning on text only, the agent can build a prompt that correctly reproduces the layout and semantics, but finer details like the people, pans, and texture of the dock all differ from the real input video.

\begin{figure*}[t]
  \centering
  \includegraphics[width=\linewidth]{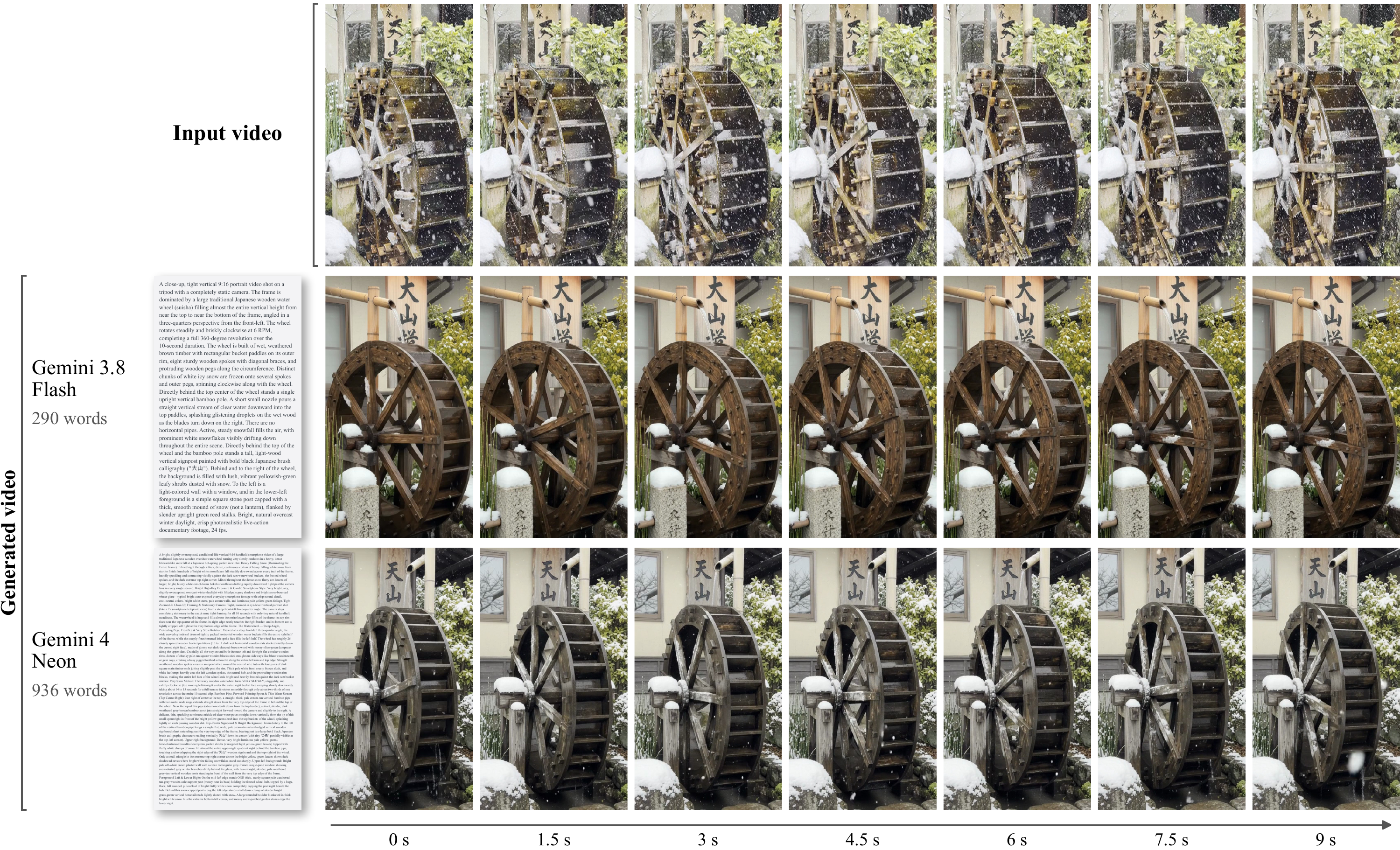}
  \caption{\textbf{Comparing different agents with our reconstruction method.}
  Top: the input video shows a turning wooden water wheel. Bottom two: generated videos from text conditioning using two different agents (Gemini 3.8 Flash and Gemini 4 Neon). We observe that Neon writes more words and can prompt Gemini Omni 1.2 to generate videos that are closer to the input video than 3.8 Flash.
}
  \label{fig:agents}
\end{figure*}

\paragraph{Frame reconstructs fine-grained appearance.}
To test image conditioning, we have the agent select one frame from the input video that can be used as a reference for generation. We found that the agent often chooses a frame where there was a notable event or change in camera. 

While text struggles to capture fine details, we observe that providing a single frame for generation is often enough to very closely reconstruct the appearance of the input video. In the same festival clip (\cref{fig:oneinput}), a frame brings back the people, their clothes and the stone texture that text leaves out.
Over our 30 SA-V clips, it brings the appearance DreamSim scores closer on 28 clips compared to text alone (\cref{tab:sav}).
Motion, however, remains hard to capture with one image. A frame can align all objects and people in a single moment, but even combining text with a frame is not always enough to get the exact timing right for how things move. We see that RAFT and tOF scores are not better than conditioning with text alone.

\paragraph{Sketches reconstruct motion.}
When tasked with sketching the input video, we find that the agent will often extract edge maps and trace a sparse set of those lines over time. During rounds, the agent tends to spend time re-drawing those lines or verifying that timing matches the input video. An example of the agent refining its sketch over rounds can be seen in Appendix \cref{fig:rounds}.

In \cref{fig:oneinput}, text+sketch still struggles to capture the exact appearance of the people, but the motion is much closer than from text alone.
Over the 30 clips, text and a sketch together have the lowest RAFT flow error of all sets (\cref{tab:sav}). The tOF scores show the same improvement.
We also report results using Pika H3 Flex~\cite{pika2026flex} as the video generation model in Appendix \cref{tab:pikasav}, since we notice some qualitative differences in how faithfully the generators follow sketches.

\begin{figure*}[t]
  \centering
  \includegraphics[width=\linewidth]{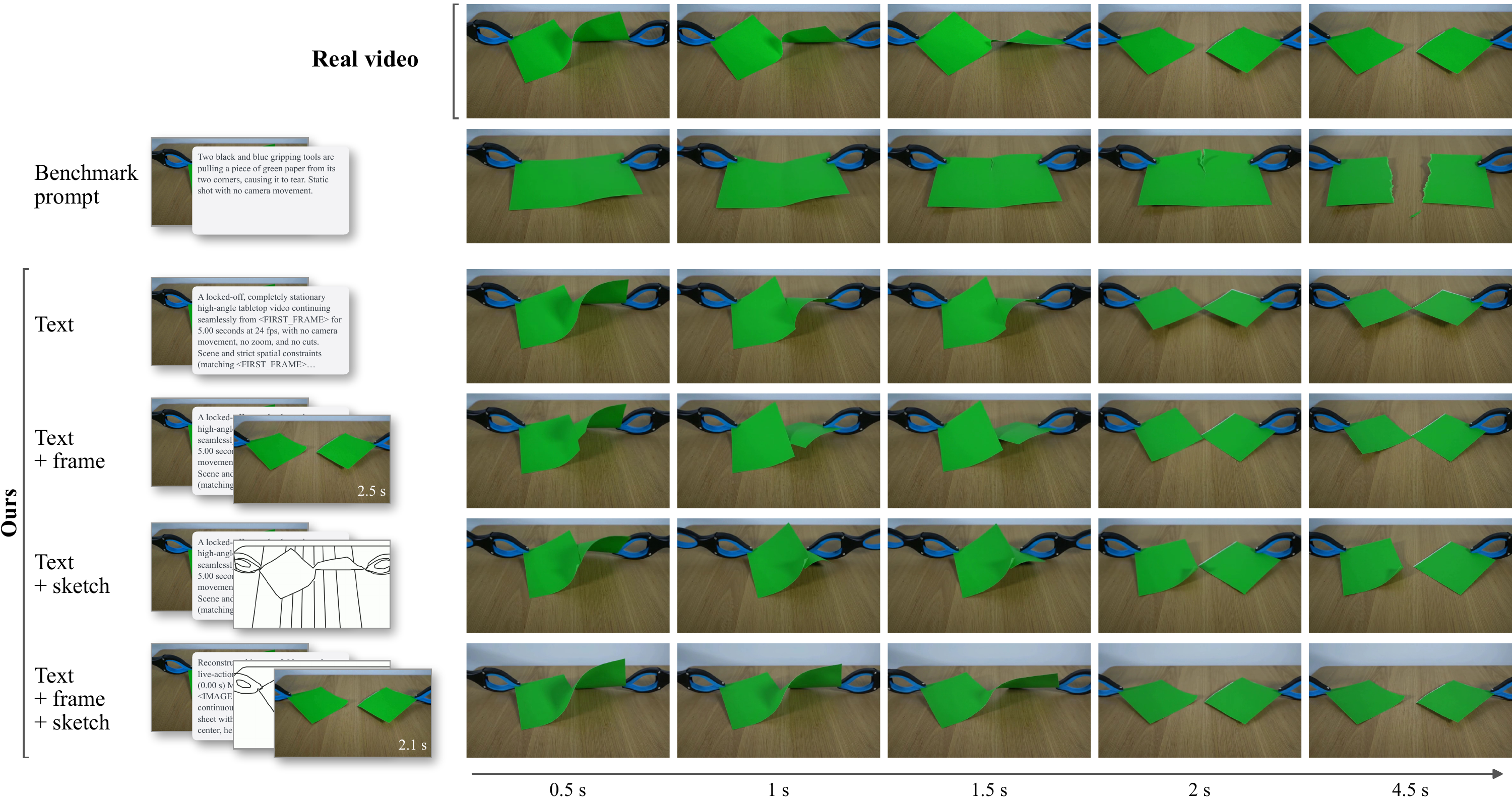}
  \caption{\textbf{Our method helps to capture correct scene physics, as shown on Physics-IQ samples.}
  Top row shows the input video. Paper is held between two grippers and torn in two. Rows below are all generated. Each receives the first real frame of the video, as per \cite{motamed2025physicsiq}. The second row conditions on the benchmark prompt, which contains a simple description of the scene, with no agent involved. 
  }
  \label{fig:physiq}
\end{figure*}

\paragraph{Combining representations gives best trade-off.}
After understanding what each type of input signal contributes to reconstruction quality on their own, we test having the agent use all three. We find that without explicit instructions, the agent notices that each type of conditioning captures different aspects of the input video best. For example, sketches can be simpler and text prompts shorter when a frame can convey appearance details (\cref{sec:appendix-drawings}).

Overall using all three gives a favorable tradeoff between both appearance and motion.
For example, in \cref{fig:oneinput}, it keeps the people and the setting from the frame, and its motion is closer than with text and a frame.
Over the 30 clips, it is closer in appearance than text alone on all but one (\cref{tab:sav}).
Sketch conditioning still leads to the best motion scores, but using all three is close.

\begin{figure*}[t]
  \centering
  \includegraphics[width=\linewidth]{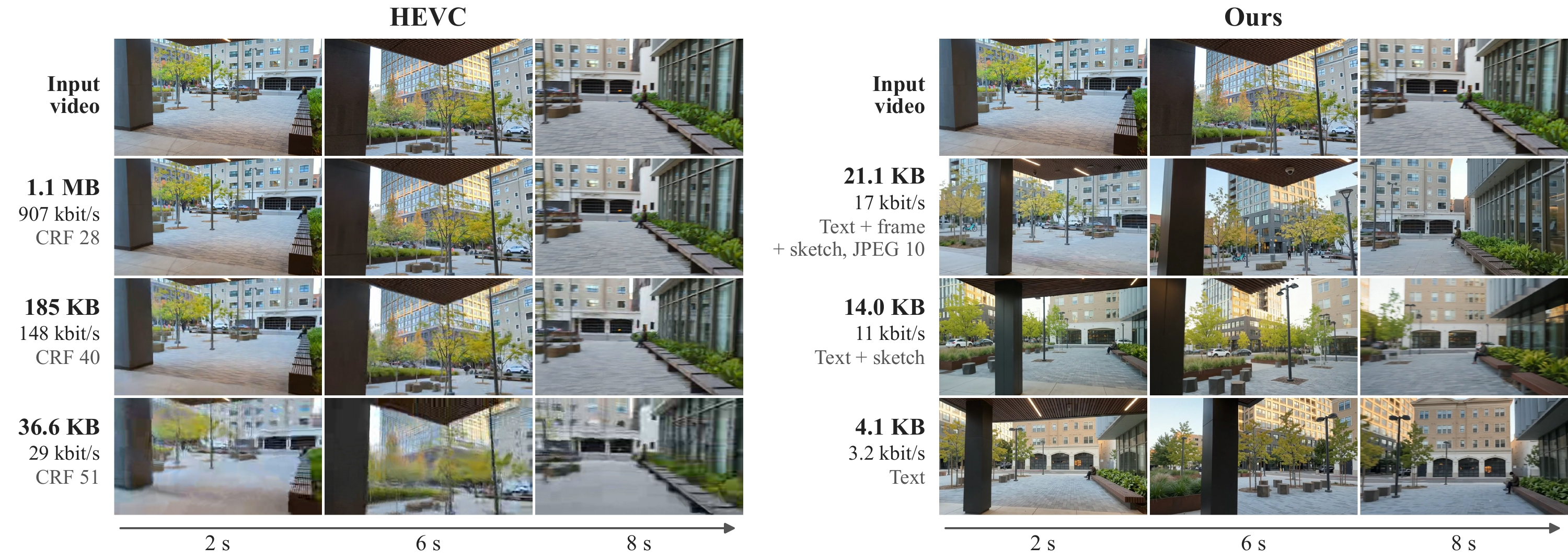}
  \caption{\textbf{At low bitrates, HEVC~\cite{sullivan2012hevc} and our method lose different information.}
  HEVC keeps the layout and timing but becomes blurry, while our videos stay sharp but do not always match structure exactly.
  The target clip is a plaza from our private video set.
  Left: HEVC from its default (CRF 28) to its lowest quality setting (CRF 51).
  Right: our videos from different inputs.
  See Appendix \Cref{fig:ladder} for more examples.}
  \label{fig:framerows}
\end{figure*}

\subsection{Comparing sketches and 3D scenes}
\label{subsec:drawings}
Agents are also strong at writing code that builds 3D scenes, so we additionally test both three.js and Blender renderings in place of sketches, as these may have advantages describing properties such as depth and camera motion.

The three.js conditioned generations are closer in appearance than the sketch to the input video, incorporating color that the sketch lacks, but motion scores often end up being similar.
three.js appears to perform better on clips where there is substantial camera motion, but this difference is minimal when the agent supplies a detailed text prompt (Appendix \cref{tab:threejs}).
\Cref{fig:drawings} compares the line sketch to three.js over time on a clip of a puppy on a leash in the snow.
The three.js scene follows the puppy's turn more closely at 5\,s, but over the whole clip the two score similarly. We also report Blender scores in the Appendix  (\cref{tab:own}).

We observe that when all three input signals (text, frame, drawing) are used, sketch-based drawings sometimes lead to better appearance scores, as the video model relies more on the exact pixels from the input frame rather than matching the blocky appearance from the 3D rendering.

\subsection{Comparing agents}
To test the effect of different agents, we additionally run our framework with Gemini 3.8 Flash and Gemini 4 Hydrogen on our private clips (\cref{sec:appendix-agents}).
\Cref{fig:agents} shows an example of text-only conditioning comparing Gemini 3.8 Flash and Gemini 4 Neon on a clip of a wooden water wheel turning.
Gemini 3.8 Flash tends to write fewer words (290 compared to 936). Flash also misreads the sign behind the wheel and does not get the angle of the wheel right.
Gemini 4 Neon on the other hand includes details such as the frost on the wheel spokes, the correct characters on the sign, and the steep viewing angle. 

For every type of conditioning, generated videos score better on average for appearance comparing Neon to Hydrogen and Flash. Motion, however, remains difficult to capture for all agents, and we observe that using the more recent Neon model does not always lead to the strongest motion scores (Appendix~\cref{tab:agentsown}).

\begin{table}[t]
  \centering
  \caption{\textbf{Reconstructing Physics-IQ recordings with our agentic method.}
  Mean score over 38 Solid Mechanics scenarios, center camera. The first real video frame is given to the video generator in all rows in addition to any conditioning.
  Score ($\pm$ the standard error) combines three IoUs, higher is better, and the pixel MSE ($\times 10^{-3}$), lower is better~\cite{motamed2025physicsiq}.
  Bold is best per column.}
  \label{tab:physiq}
  \scriptsize
  \setlength{\tabcolsep}{2pt}
  \begin{tabular}{@{}lccccc@{}}
    \toprule
    & & \multicolumn{3}{c}{IoU $\uparrow$} & \\
    \cmidrule(lr){3-5}
    Inputs & Score $\uparrow$ & Spatial & Spatiotemp. & Weighted & MSE $\downarrow$ \\
    \midrule
    Benchmark prompt, no agent & 35.3{\tiny${\pm}$3.3} & 0.375 & 0.149 & 0.198 & 9.72 \\
\midrule
Text & 63.3{\tiny${\pm}$3.6} & 0.565 & 0.547 & 0.374 & 8.32 \\
Text + frame & 67.5{\tiny${\pm}$3.7} & \textbf{0.628} & 0.519 & 0.422 & \textbf{4.14} \\
Text + sketch & \textbf{68.9}{\tiny${\pm}$3.5} & 0.615 & \textbf{0.577} & \textbf{0.431} & 5.16 \\
Text + frame + sketch & 65.7{\tiny${\pm}$3.4} & 0.571 & 0.547 & 0.397 & 5.52 \\

    \bottomrule
  \end{tabular}
\end{table}

\subsection{Recovering physics}
\label{sec:worldmodeling}
Physics-IQ tests whether video models understand physical principles, by asking them to continue real recordings of physical experiments~\cite{motamed2025physicsiq, radsch2026physicsiqverified}.
Our method asks a complementary question: \textit{what input does a video model need so that a continuation matches the real recording?}
Prior work suggests that stating the true outcome~\cite{luo2026fliptest} or simulating the scene with an agent~\cite{omahony2026vdaworld} improves physical predictions, so we expect our conditioning to help as well.

We test all 38 Solid Mechanics scenarios (center camera), and score against the first recording. To match the benchmark design, the only change we make to our method is to include the first frame of the real video  with every conditioning setting (\cref{tab:physiq}). We also report results omitting the first frame (\cref{sec:appendix-physiq}). Using the benchmark's default prompt, generated videos often do not match the real recordings. For example, in \cref{fig:physiq} the video model generates a sheet of paper that opens flat and tears slowly from the top. With the agent's inputs, the generated videos correctly show the paper twisting and splitting in two at a narrow point. Using all three conditioning inputs, the exact moment the paper tears comes closest to the real video. Looking at the numerical scores, we observe that adding a sketch to text improves the spatiotemporal component of the Physics-IQ score, the dimension most sensitive to timing.

\subsection{Long videos}
\label{sec:longvideos}
Although Gemini Omni makes at most 10--15\,s clips at a time when video references are provided, longer videos can be reconstructed chunk by chunk with our method. We have the agent look at the video 10\,s at a time, and write conditioning inputs for each chunk. After each chunk, we carry over the last generated frame as the starting frame of the next. We reconstruct three videos of about 30\,s this way. See the Appendix for qualitative (\cref{fig:longtake}) and quantitative (\cref{tab:longvideos}) results.

\section{Applications to Compression}
\label{sec:applications}

\begin{figure}[t]
\vspace{-0.5em}
  \centering
  \includegraphics[width=\linewidth]{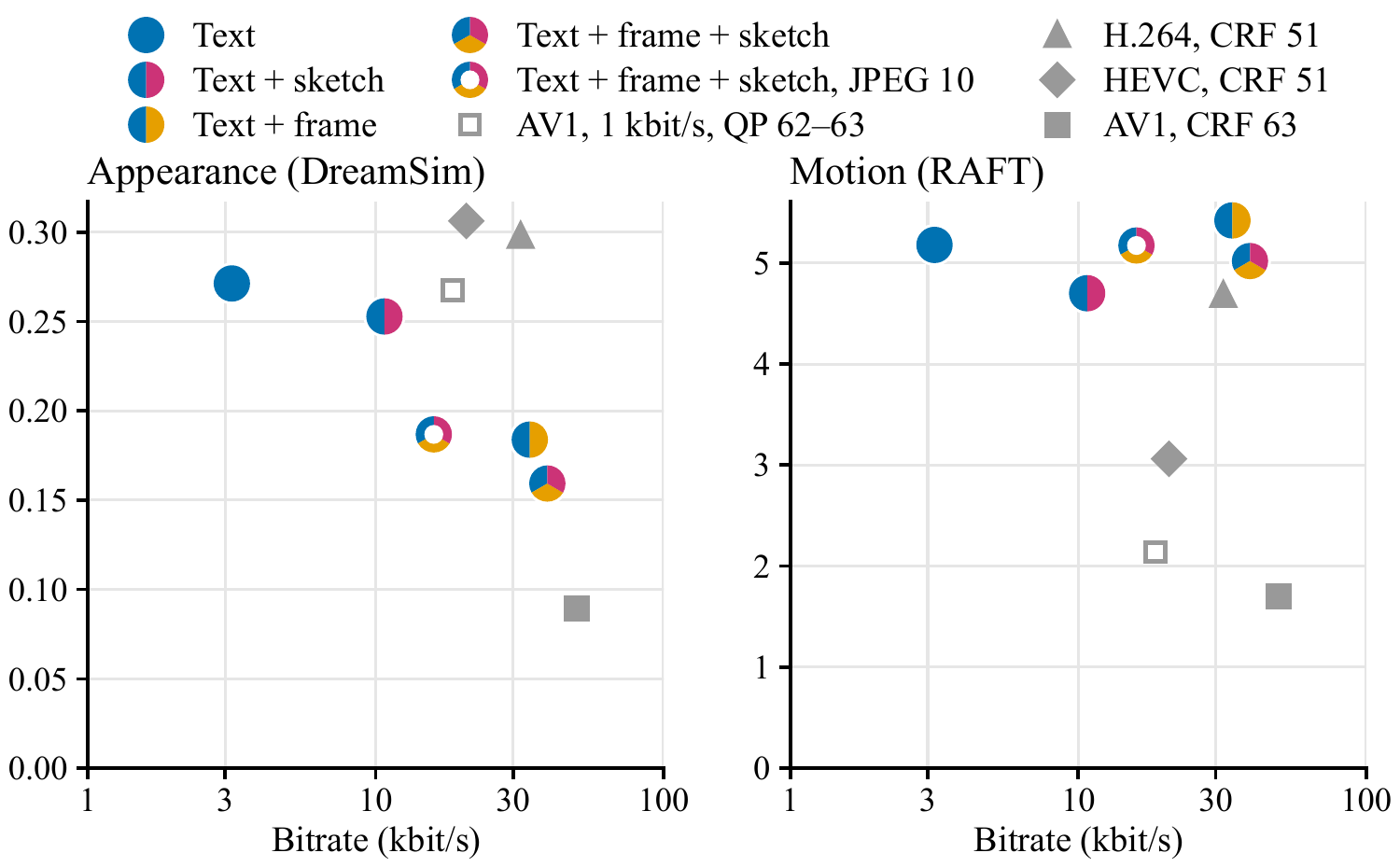}
  \caption{\textbf{Appearance and motion score versus bitrate for our method compared to standard video codecs.}
  Mean over 30 video clips from the SA-video dataset~\cite{ravi2024sam2}, lower is closer to the input video.
  Dot color indicates the conditioning from our method: text (blue), a frame (orange) or a sketch (pink).
  Gray marks are standard codecs at their lowest quality settings (\cref{sec:compression}).
  Marks with a white center are smaller settings of the same method (Appendix \cref{tab:bpp}).}
  \label{fig:compression}
  \vspace{-0.8em}
\end{figure}

\label{sec:compression}

Here, we ask whether our conditioning inputs enable us to not only reconstruct a video but also \textit{compress} it. We consider the frozen video model as a codec, and the text, frame, and sketch as a compressed encoding of a real video. Prior works on generative codecs use a similar setup. They compress videos or images into prompts~\cite{wu2024promptus}, semantic conditions~\cite{disco2025}, motion trajectories~\cite{tgvc2025}, text and sketches~\cite{lei2023textsketch}, or text and image features~\cite{careil2024perco}, or use a frozen diffusion model with a shared seed as the decoder~\cite{theis2022lossy,ohayon2025ddcm,vaisman2026turboddcm}. Concurrent work~\cite{chai2026ddcmcodec} uses noise indices as the code.

Unlike these prior works, our agent framework allows us to trade off size and fidelity by selecting types of encoding, and even asking the agent to stay within a specified budget. We keep all agent instructions the same as in \cref{sec:method}, and optionally reduce the JPEG quality of the frame from 75 to 10 to compress further.
We treat the compressed video file as everything the video model receives from the agent: the text prompt, the code of the sketch, and a selected frame as a JPEG.
We compress the prompt and the sketch code losslessly when reporting sizes (Appendix \cref{sec:appendix-sizes}).

For comparison, we compress each real video with H.264~\cite{wiegand2003h264}, HEVC~\cite{sullivan2012hevc} and AV1~\cite{han2021av1}, at the same size as our videos, $640\times360$ at 24\,fps. Their quality is set with a constant rate factor (CRF), where a higher CRF gives a smaller file with lower quality. We use the highest CRF of each codec, 51 for H.264 and HEVC and 63 for AV1. \Cref{fig:compression} plots the appearance score (DreamSim) and the motion score (RAFT) against bitrate, averaging over 30 SA-V clips. \Cref{fig:compressionown} in the Appendix shows our private clips.
Every set of our inputs in the plot is closer in appearance to the input video than H.264 and HEVC, even text alone at about a sixth of the size of HEVC.
The codecs, however, score better on motion, and AV1 is also closer in appearance at a larger file.

\subsection{Information loss from compression}
Standard video codecs make a file smaller by keeping less detail in every frame, so at its lowest quality setting the video often becomes blurry (\cref{fig:framerows}).
Our method loses information differently. The video model can already generate realistic videos from very little input, so the files only describe what is needed to reconstruct it. The output thus stays sharp, but details such as the exact shape of an object can change.
For example, in \cref{fig:framerows}, HEVC matches the camera view but becomes blurry around the trees. Our video is sharp, but the pillar's position relative to the trees is wrong at 2\,s.

\begin{table}[t]
  \centering
  \caption{\textbf{Our method vs HEVC and AV1 at low bitrates.}
  Mean over 30 SA-V clips and our 5 private clips, 10\,s each.
  Ours is the text+frame+sketch condition, with frame at JPEG quality 10. The codec's file is at least as large as ours on every clip (\cref{sec:appendix-sizes}).
 Win rate vs ours: how often people chose the codec's video over ours in a user study when asked to judge overall and for motion (\cref{sec:appendix-people}). Below 50\%, ours was chosen more often.}
  \label{tab:compression}
  \footnotesize
  \setlength{\tabcolsep}{2pt}
  \resizebox{\linewidth}{!}{%
  \begin{tabular}{@{}lrrcccc@{}}
    \toprule
    & & & & & \multicolumn{2}{c}{Win rate vs ours $\uparrow$} \\
    \cmidrule(l){6-7}
    & KB & kbit/s & DreamSim $\downarrow$ & RAFT $\downarrow$ & Overall & Motion \\
    \midrule
    \multicolumn{7}{@{}l}{\emph{public}} \\
HEVC, CRF 45--51 & 27.6 & 22 & 0.279 & 3.01 & 34\% & 43\% \\
AV1, 1\,kbit/s, QP 54--63 & 25.9 & 21 & 0.227 & 2.08 & 43\% & 51\% \\
AV1, half resolution & 25.3 & 20 & \textbf{0.168} & \textbf{2.00} & 48\% & 51\% \\
Ours & \textbf{19.9} & \textbf{16} & 0.187 & 5.17 & -- & -- \\
\midrule
\multicolumn{7}{@{}l}{\emph{private}} \\
HEVC, CRF 48--51 & 35.2 & 28 & 0.285 & 2.35 & 32\% & 32\% \\
AV1, 1\,kbit/s, QP 61--63 & 38.8 & 31 & 0.244 & \textbf{1.45} & 37\% & 50\% \\
AV1, half resolution & 34.9 & 28 & 0.199 & 1.59 & 43\% & 48\% \\
Ours & \textbf{23.5} & \textbf{19} & \textbf{0.172} & 4.95 & -- & -- \\
 
    \bottomrule
  \end{tabular}}
  \vspace{-0.5em}
\end{table}

\subsection{Compression at low bitrates}
Next, we compare our method with standard codecs at similar, low bitrates.
For our method, we use text+frame+sketch conditioning files with frame at JPEG quality 10.
We compare with HEVC and AV1 both quantitatively and with a small user study (\cref{tab:compression}). We show participants the real video and two compressed videos, one from a codec and one from our method, and ask which one is closer overall to the input and which one matches motion best (\cref{sec:appendix-people}).

To match HEVC to our size, we use its highest CRF. HEVC beats our method on motion (RAFT), but our appearance (DreamSim) is better (\cref{tab:compression}). People choose our generated videos over HEVC more often overall and for motion. The highest CRF for AV1 gives a much bigger file size than our method, so we try two strategies to compress AV1 further (\cref{fig:ladder,sec:appendix-sizes}). First, we try setting a very low target bitrate, 1\,kbit/s, and limit the quality of every frame to a quantization parameter (QP) of 62 or 63. Second, we encode the video at half its width and height, and upsample the decoded video to full size. Neither is standard for AV1, but the sizes are a closer match for our method.

AV1 has better motion scores than our videos with both strategies, and at half resolution its appearance score is also better on the public clips. In our user study, however, our videos are selected about as often as AV1 when asking about overall similarity and motion on both our public and private clips (\cref{tab:compression}).
At larger file sizes, we expect people to choose AV1 more often, but for $<$20\,kbit/s our method compares favorably. Future work could improve compression as an application by training both the agent and video model directly for this task.

\section{Limitations}
\label{sec:limitations}
We do not train the agents or video models for our reconstruction task, so we sometimes observe failures of both to follow instructions or conditioning signals.
For example, occasionally the video model copies the sketch exactly or ignores it altogether (\cref{sec:appendix-failures}).
To save time and cost, we limit the agent to three rounds. On our private clips, we find that allowing up to 30 generations improves appearance scores, suggesting there is room for improvement. Motion scores also improve on average, but less so than appearance (\cref{sec:appendix-search}). We also expect that the agent could discover even better inputs with optimized search, similar to prompt optimization for LLMs~\cite{agrawal2025gepa}.
Finally, in our framework the agent self-judges its output, so it can sometimes miss details. We expect that better self-verification~\cite{kwok2026verifier} or even an explicit critic agent could improve results. %

\section{Conclusion}
\label{sec:conclusion}

We present an agentic framework that reconstructs real videos with a pretrained video generative model from text, frame, and sketch inputs. We find that text conditioning can recover the overall scene, a selected frame the detailed appearance, and a sketch the motion.
Here we are concerned with how little information we need to rebuild a real video, rather than obtaining the most specific rendering or prompt.
If we already have a video model that provides good coverage of the visual world, then all we need is to find the input that can bring the video out. We use the agent in our method to automate this search.
As video models improve, we expect conditioning signals could become even more compact -- opening up new possibilities for video compression.

\section*{Acknowledgements}
AH was supported by the National Defense Science and Engineering Graduate (NDSEG) Fellowship Program.  
This material is based upon work supported by the Air Force Office of Scientific Research under award number FA9550-25-C-B010 in the amount of \$143,000.
Additional funding was provided by ONR MURI, the Howard Friesen Endowed Chair, the BMFTR (FKZ: 16IS24060), and the DFG (SFB 1233, project number: 276693517). Furthermore, this work was supported by a Gemini Academic Program Award from Google.  

\par %
\clearpage

{
    \small
    \bibliographystyle{ieeenat_fullname}
    \bibliography{main}

\begin{thebibliography}{65}
\providecommand{\natexlab}[1]{#1}
\providecommand{\url}[1]{\texttt{#1}}
\expandafter\ifx\csname urlstyle\endcsname\relax
  \providecommand{\doi}[1]{doi: #1}\else
  \providecommand{\doi}{doi: \begingroup \urlstyle{rm}\Url}\fi

\bibitem[Adelson and Pentland(1996)]{adelson1996shading}
Edward~H. Adelson and Alex~P. Pentland.
\newblock The perception of shading and reflectance.
\newblock In \emph{Perception as {B}ayesian Inference}, pages 409--424.
  Cambridge University Press, 1996.

\bibitem[Agrawal et~al.(2025)Agrawal, Tan, Soylu, Ziems, Khare, Opsahl-Ong,
  Singhvi, Shandilya, Ryan, Jiang, Potts, Sen, Dimakis, Stoica, Klein, Zaharia,
  and Khattab]{agrawal2025gepa}
Lakshya~A Agrawal, Shangyin Tan, Dilara Soylu, Noah Ziems, Rishi Khare, Krista
  Opsahl-Ong, Arnav Singhvi, Herumb Shandilya, Michael~J Ryan, Meng Jiang,
  Christopher Potts, Koushik Sen, Alexandros~G. Dimakis, Ion Stoica, Dan Klein,
  Matei Zaharia, and Omar Khattab.
\newblock {GEPA: Reflective Prompt Evolution Can Outperform Reinforcement
  Learning}.
\newblock \emph{arXiv preprint arXiv:2507.19457}, 2025.

\bibitem[Bahng et~al.(2025)Bahng, Chan, Durand, and Isola]{bahng2025cycle}
Hyojin Bahng, Caroline Chan, Fredo Durand, and Phillip Isola.
\newblock {Cycle Consistency as Reward: Learning Image-Text Alignment without
  Human Preferences}.
\newblock \emph{arXiv preprint arXiv:2506.02095}, 2025.

\bibitem[Burgert et~al.(2025)Burgert, Xu, Xian, Pilarski, Clausen, He, Ma,
  Deng, Li, Mousavi, Ryoo, Debevec, and Yu]{burgert2025gowiththeflow}
Ryan Burgert, Yuancheng Xu, Wenqi Xian, Oliver Pilarski, Pascal Clausen,
  Mingming He, Li Ma, Yitong Deng, Lingxiao Li, Mohsen Mousavi, Michael Ryoo,
  Paul Debevec, and Ning Yu.
\newblock {Go-with-the-Flow: Motion-Controllable Video Diffusion Models Using
  Real-Time Warped Noise}.
\newblock \emph{arXiv preprint arXiv:2501.08331}, 2025.

\bibitem[Careil et~al.(2023)Careil, Muckley, Verbeek, and
  Lathuili{\`e}re]{careil2024perco}
Marl{\`e}ne Careil, Matthew~J. Muckley, Jakob Verbeek, and St{\'e}phane
  Lathuili{\`e}re.
\newblock {Towards Image Compression with Perfect Realism at Ultra-Low
  Bitrates}.
\newblock \emph{arXiv preprint arXiv:2310.10325}, 2023.

\bibitem[Chai(2026)]{chai2026ddcmcodec}
Wenhao Chai.
\newblock {Vision Generators Are Super Compressors}.
\newblock Blog post, \url{https://wenhaochai.com/blogs/ddcm-video.html}, 2026.

\bibitem[Chan et~al.(2022)Chan, Durand, and Isola]{chan2022informative}
Caroline Chan, Fredo Durand, and Phillip Isola.
\newblock {Learning to generate line drawings that convey geometry and
  semantics}.
\newblock \emph{arXiv preprint arXiv:2203.12691}, 2022.

\bibitem[Chen et~al.(2026)Chen, Lin, and Zhang]{chen2026codeworld}
Yiwen Chen, Guosheng Lin, and Chi Zhang.
\newblock {Code World Model: Coding Agent as World Brain}.
\newblock \emph{arXiv preprint arXiv:2608.25927}, 2026.

\bibitem[Chu et~al.(2018)Chu, Xie, Mayer, Leal-Taix{\'e}, and
  Thuerey]{chu2020tecogan}
Mengyu Chu, You Xie, Jonas Mayer, Laura Leal-Taix{\'e}, and Nils Thuerey.
\newblock {Learning Temporal Coherence via Self-Supervision for GAN-based Video
  Generation}.
\newblock \emph{arXiv preprint arXiv:1811.09393}, 2018.

\bibitem[Ding et~al.(2020)Ding, Ma, Wang, and Simoncelli]{ding2020dists}
Keyan Ding, Kede Ma, Shiqi Wang, and Eero~P. Simoncelli.
\newblock {Image Quality Assessment: Unifying Structure and Texture
  Similarity}.
\newblock \emph{arXiv preprint arXiv:2004.07728}, 2020.

\bibitem[Fu et~al.(2023)Fu, Tamir, Sundaram, Chai, Zhang, Dekel, and
  Isola]{fu2023dreamsim}
Stephanie Fu, Netanel Tamir, Shobhita Sundaram, Lucy Chai, Richard Zhang, Tali
  Dekel, and Phillip Isola.
\newblock {DreamSim: Learning New Dimensions of Human Visual Similarity using
  Synthetic Data}.
\newblock \emph{arXiv preprint arXiv:2306.09344}, 2023.

\bibitem[Garibi et~al.(2024)Garibi, Patashnik, Voynov, Averbuch-Elor, and
  Cohen-Or]{garibi2024renoise}
Daniel Garibi, Or Patashnik, Andrey Voynov, Hadar Averbuch-Elor, and Daniel
  Cohen-Or.
\newblock {ReNoise: Real Image Inversion Through Iterative Noising}.
\newblock \emph{arXiv preprint arXiv:2403.14602}, 2024.

\bibitem[Gatti et~al.(2026)Gatti, Jenni, Heilbron, and
  Damen]{gatti2026morethanoneway}
Prajwal Gatti, Simon Jenni, Fabian~Caba Heilbron, and Dima Damen.
\newblock {More Than One Way to Crack an Egg: Manner-Conditioned Egocentric
  Video Generation of Everyday Actions}.
\newblock \emph{arXiv preprint arXiv:2612.05906}, 2026.

\bibitem[G{\'o}mez-Nogales et~al.(2026)G{\'o}mez-Nogales, Lu, Zhuang, Zhou, and
  Zhou]{gomez2026c2r}
Gonzalo G{\'o}mez-Nogales, Daohan Lu, Peiye Zhuang, Tinghui Zhou, and Yi Zhou.
\newblock {Pair-Free Coarse-to-Real Video Generation via Real-to-Coarse Image
  Supervision}.
\newblock \emph{arXiv preprint arXiv:2610.28954}, 2026.

\bibitem[{Google DeepMind}(2026)]{google2026omni12flash}
{Google DeepMind}.
\newblock {Gemini Omni 1.2 Flash Model Card}.
\newblock
  \url{https://deepmind.google/models/model-cards/gemini-omni-1-2-flash/},
  2026.
\newblock Accessed 2026-11-16.

\bibitem[Gu et~al.(2025)Gu, Yan, Lu, Li, Dou, Si, Dong, Liu, Lin, Liu, Wang,
  and Liu]{gu2025das}
Zekai Gu, Rui Yan, Jiahao Lu, Peng Li, Zhiyang Dou, Chenyang Si, Zhen Dong,
  Qifeng Liu, Cheng Lin, Ziwei Liu, Wenping Wang, and Yuan Liu.
\newblock {Diffusion as Shader: 3D-aware Video Diffusion for Versatile Video
  Generation Control}.
\newblock \emph{arXiv preprint arXiv:2501.03847}, 2025.

\bibitem[Guo et~al.(2024)Guo, Yang, Rao, Agrawala, Lin, and
  Dai]{guo2024sparsectrl}
Yuwei Guo, Ceyuan Yang, Anyi Rao, Maneesh Agrawala, Dahua Lin, and Bo Dai.
\newblock {SparseCtrl: Adding Sparse Controls to Text-to-Video Diffusion
  Models}.
\newblock In \emph{ECCV}, 2024.

\bibitem[Han et~al.(2021)Han, Li, Mukherjee, Chiang, Grange, Chen, Su, Parker,
  Deng, Joshi, Chen, Wang, Wilkins, Xu, and Bankoski]{han2021av1}
Jingning Han, Bohan Li, Debargha Mukherjee, Ching-Han Chiang, Adrian Grange,
  Cheng Chen, Hui Su, Sarah Parker, Sai Deng, Urvang Joshi, Yue Chen, Yunqing
  Wang, Paul Wilkins, Yaowu Xu, and James Bankoski.
\newblock A technical overview of {AV1}.
\newblock \emph{Proc. IEEE}, 109\penalty0 (9):\penalty0 1435--1462, 2021.

\bibitem[Harrington et~al.(2026)Harrington, Koepke, Karthik, Darrell, and
  Efros]{harrington2026never}
Anne Harrington, A.~Sophia Koepke, Shyamgopal Karthik, Trevor Darrell, and
  Alexei~A. Efros.
\newblock {It's Never Too Late: Noise Optimization for Collapse Recovery in
  Trained Diffusion Models}.
\newblock In \emph{CVPR}, 2026.

\bibitem[He et~al.(2026)He, Luo, Ma, and Averbuch-Elor]{he2026seig}
Guangzhao He, Rundong Luo, Wei-Chiu Ma, and Hadar Averbuch-Elor.
\newblock {Thinking in Blender: Staged Executable Inverse Graphics with
  Vision-Language Models}.
\newblock \emph{arXiv preprint arXiv:2606.02580}, 2026.

\bibitem[Hu et~al.(2024)Hu, Iscen, Jain, Kipf, Yue, Ross, Schmid, and
  Fathi]{hu2024scenecraft}
Ziniu Hu, Ahmet Iscen, Aashi Jain, Thomas Kipf, Yisong Yue, David~A. Ross,
  Cordelia Schmid, and Alireza Fathi.
\newblock {SceneCraft: An LLM Agent for Synthesizing 3D Scene as Blender Code}.
\newblock \emph{arXiv preprint arXiv:2403.01248}, 2024.

\bibitem[Huh et~al.(2024)Huh, Cheung, Wang, and Isola]{huh2024platonic}
M. Huh, B. Cheung, T. Wang, and P. Isola.
\newblock {Position: The Platonic Representation Hypothesis}.
\newblock In \emph{International Conference on Machine Learning (ICML)}, pages
  20617--20642, 2024.
\newblock arXiv:2405.07987.

\bibitem[Jiang et~al.(2025)Jiang, Han, Mao, Zhang, Pan, and Liu]{jiang2025vace}
Zeyinzi Jiang, Zhen Han, Chaojie Mao, Jingfeng Zhang, Yulin Pan, and Yu Liu.
\newblock {VACE: All-in-One Video Creation and Editing}.
\newblock \emph{arXiv preprint arXiv:2503.07598}, 2025.

\bibitem[Jung and Jeong(2026)]{jung2026mvip}
Yerin Jung and Jongheon Jeong.
\newblock {Meta Inverse Prompting for Video Generative Models}.
\newblock \emph{arXiv preprint arXiv:2610.24965}, 2026.

\bibitem[Koepke et~al.(2026)Koepke, Zverev, Ginosar, and
  Efros]{koepke2026plato}
A.~Sophia Koepke, Daniil Zverev, Shiry Ginosar, and Alexei~A. Efros.
\newblock {Back into Plato's Cave: Examining Cross-modal Representational
  Convergence at Scale}.
\newblock \emph{arXiv preprint arXiv:2604.18572}, 2026.

\bibitem[Kwok et~al.(2026)Kwok, Li, Atreya, Liu, Jiang, Finn, Pavone, Stoica,
  and Mirhoseini]{kwok2026verifier}
Jacky Kwok, Shulu Li, Pranav Atreya, Yuejiang Liu, Yixing Jiang, Chelsea Finn,
  Marco Pavone, Ion Stoica, and Azalia Mirhoseini.
\newblock {LLM-as-a-Verifier: A General-Purpose Verification Framework}.
\newblock \emph{arXiv preprint arXiv:2607.05391}, 2026.

\bibitem[Lei et~al.(2023)Lei, Uslu, Hassani, and Bidokhti]{lei2023textsketch}
E. Lei, Y.~B. Uslu, H. Hassani, and S.~Saeedi Bidokhti.
\newblock {Text + Sketch: Image Compression at Ultra Low Rates}.
\newblock In \emph{ICML Workshop on Neural Compression}, 2023.
\newblock arXiv:2307.01944.

\bibitem[Li et~al.(2026)Li, Yu, Wang, Xueyun, Zhang, Li, Zhao, Gu, Ren, Liu,
  and Huang]{li2026avaencoder}
Chuyue Li, Jinpeng Yu, Haozhe Wang, Tian Xueyun, Zhijing Zhang, Bingnan Li,
  Yining Zhao, Shuqi Gu, Kan Ren, Jiaming Liu, and Ruihua Huang.
\newblock {AVA-Encoder: Learning to Represent Videos via Reconstruction-Driven
  Agentic Self-Evolution}.
\newblock \emph{arXiv preprint arXiv:2608.12313}, 2026.

\bibitem[Li et~al.(2023)Li, Li, Yang, Liu, Yue, Lin, and Xu]{li2024stem}
Maomao Li, Yu Li, Tianyu Yang, Yunfei Liu, Dongxu Yue, Zhihui Lin, and Dong Xu.
\newblock {A Video is Worth 256 Bases: Spatial-Temporal
  Expectation-Maximization Inversion for Zero-Shot Video Editing}.
\newblock \emph{arXiv preprint arXiv:2312.05856}, 2023.

\bibitem[Liang et~al.(2026)Liang, Zhang, Qian, Chen, and Wan]{liang2026cvm}
Zhiyang Liang, Jiawei Zhang, Guocheng Qian, Dongdong Chen, and Ziyu Wan.
\newblock {Code Video Model}.
\newblock Preprint, \url{https://code-video-model.github.io/tech_report.pdf},
  2026.

\bibitem[Luo et~al.(2026)Luo, Yu, Yu, Cao, Sun, Yang, Hua, Hao, Dimakis, Xu,
  Chi, Wang, and Liu]{luo2026fliptest}
Romy~Mi Luo, Lijun Yu, Adams~Wei Yu, Ang Cao, Baochen Sun, Ming-Hsuan Yang, Nan
  Hua, Yuan Hao, Alex Dimakis, Ya Xu, Ed~H. Chi, Xuezhi Wang, and Yinxiao Liu.
\newblock {The Flip Test: Video World Models Fail to Learn the World State}.
\newblock \url{https://romyluo.com/blog/fliptest}, 2026.

\bibitem[Mahajan et~al.(2024)Mahajan, Rahman, Yi, and
  Sigal]{mahajan2024prompting}
S. Mahajan, T. Rahman, K.~M. Yi, and L. Sigal.
\newblock {Prompting Hard or Hardly Prompting: Prompt Inversion for
  Text-to-Image Diffusion Models}.
\newblock In \emph{CVPR}, 2024.
\newblock arXiv:2312.12416.

\bibitem[Meng et~al.(2021)Meng, He, Song, Song, Wu, Zhu, and
  Ermon]{meng2022sdedit}
Chenlin Meng, Yutong He, Yang Song, Jiaming Song, Jiajun Wu, Jun-Yan Zhu, and
  Stefano Ermon.
\newblock {SDEdit: Guided Image Synthesis and Editing with Stochastic
  Differential Equations}.
\newblock \emph{arXiv preprint arXiv:2108.01073}, 2021.

\bibitem[{MiniMax}(2026)]{minimax2026h3}
{MiniMax}.
\newblock {MiniMax-H3}.
\newblock \url{https://huggingface.co/MiniMaxAI/MiniMax-H3}, 2026.

\bibitem[Mokady et~al.(2022)Mokady, Hertz, Aberman, Pritch, and
  Cohen-Or]{mokady2023nulltext}
Ron Mokady, Amir Hertz, Kfir Aberman, Yael Pritch, and Daniel Cohen-Or.
\newblock {Null-text Inversion for Editing Real Images using Guided Diffusion
  Models}.
\newblock \emph{arXiv preprint arXiv:2211.09794}, 2022.

\bibitem[Motamed et~al.(2025)Motamed, Culp, Swersky, Jaini, and
  Geirhos]{motamed2025physicsiq}
Saman Motamed, Laura Culp, Kevin Swersky, Priyank Jaini, and Robert Geirhos.
\newblock {Do generative video models understand physical principles?}
\newblock \emph{arXiv preprint arXiv:2501.09038}, 2025.

\bibitem[Ohayon et~al.(2025)Ohayon, Manor, Michaeli, and Elad]{ohayon2025ddcm}
G. Ohayon, H. Manor, T. Michaeli, and M. Elad.
\newblock {Compressed Image Generation with Denoising Diffusion Codebook
  Models}.
\newblock In \emph{International Conference on Machine Learning (ICML)}, 2025.
\newblock arXiv:2502.01189.

\bibitem[O'Mahony et~al.(2025)O'Mahony, Cipolla, and
  Tewari]{omahony2026vdaworld}
Felix O'Mahony, Roberto Cipolla, and Ayush Tewari.
\newblock {VDAWorld: World Modelling via VLM-Directed Abstraction and
  Simulation}.
\newblock \emph{arXiv preprint arXiv:2512.11061}, 2025.

\bibitem[{Pexels}(2026)]{pexels7030396}
{Pexels}.
\newblock {Pexels: Free Stock Videos}.
\newblock \url{https://www.pexels.com/videos/}, 2026.
\newblock Accessed 2026-12-16.

\bibitem[{Pika Research}(2026)]{pika2026flex}
{Pika Research}.
\newblock {Pika H3 Flex Technical Deep Dive}.
\newblock \url{https://pika.art/blog/pika-h3-flex-research}, 2026.

\bibitem[R{\"a}dsch et~al.(2026)R{\"a}dsch, Asano, Kuehne, Bauer, Jaini,
  Geirhos, and L{\"u}th]{radsch2026physicsiqverified}
Tim R{\"a}dsch, Yuki~M Asano, Hilde Kuehne, Stefan Bauer, Priyank Jaini, Robert
  Geirhos, and Carsten~T. L{\"u}th.
\newblock {Physics-IQ Verified}.
\newblock \emph{arXiv preprint arXiv:2606.18943}, 2026.

\bibitem[{Rapidata}(2026)]{rapidata2026}
{Rapidata}.
\newblock Rapidata.
\newblock \url{https://www.rapidata.ai/}, 2026.
\newblock Accessed: 2026-12-30.

\bibitem[Ravi et~al.(2024)Ravi, Gabeur, Hu, Hu, Ryali, Ma, Khedr, R{\"a}dle,
  Rolland, Gustafson, Mintun, Pan, Alwala, Carion, Wu, Girshick, Doll{\'a}r,
  and Feichtenhofer]{ravi2024sam2}
Nikhila Ravi, Valentin Gabeur, Yuan-Ting Hu, Ronghang Hu, Chaitanya Ryali,
  Tengyu Ma, Haitham Khedr, Roman R{\"a}dle, Chloe Rolland, Laura Gustafson,
  Eric Mintun, Junting Pan, Kalyan~Vasudev Alwala, Nicolas Carion, Chao-Yuan
  Wu, Ross Girshick, Piotr Doll{\'a}r, and Christoph Feichtenhofer.
\newblock {SAM} 2: Segment anything in images and videos.
\newblock \emph{arXiv preprint arXiv:2408.00714}, 2024.

\bibitem[Ren et~al.(2025)Ren, Zhan, Yu, and Tao]{ren2025arpo}
Zhiyao Ren, Yibing Zhan, Baosheng Yu, and Dacheng Tao.
\newblock {Reverse Prompt: Cracking the Recipe Inside Text-to-Image
  Generation}.
\newblock \emph{arXiv preprint arXiv:2503.19937}, 2025.

\bibitem[Shen et~al.(2026)Shen, Kova{\v{c}}i{\v{c}}, Kulits, Wang, Li,
  Tenenbaum, Yuille, Chen, and Wu]{shen2026fourdcodebench}
Ruihong Shen, {\v{Z}}iga Kova{\v{c}}i{\v{c}}, Peter Kulits, Xingrui Wang,
  Zizhang Li, Joshua~B. Tenenbaum, Alan Yuille, Jieneng Chen, and Jiajun Wu.
\newblock {4DCodeBench: Benchmarking Agents on Inverse Graphics of Dynamic
  Scenes}.
\newblock \emph{arXiv preprint arXiv:2610.03715}, 2026.

\bibitem[Singer et~al.(2025)Singer, Rotstein, Mann, Kimmel, and
  Litany]{singer2026ttm}
Assaf Singer, Noam Rotstein, Amir Mann, Ron Kimmel, and Or Litany.
\newblock {Time-to-Move: Training-Free Motion Controlled Video Generation via
  Dual-Clock Denoising}.
\newblock \emph{arXiv preprint arXiv:2511.08633}, 2025.

\bibitem[Sullivan et~al.(2012)Sullivan, Ohm, Han, and
  Wiegand]{sullivan2012hevc}
Gary~J. Sullivan, Jens-Rainer Ohm, Woo-Jin Han, and Thomas Wiegand.
\newblock Overview of the high efficiency video coding ({HEVC}) standard.
\newblock \emph{IEEE Trans. Circuits Syst. Video Technol.}, 22\penalty0
  (12):\penalty0 1649--1668, 2012.

\bibitem[Tang et~al.(2026)Tang, Shimada, Meng, Bi, Liu, Wang, Xiao, Tan, Zhang,
  Huang, Liang, Shen, Song, Vosoughi, Feng, Filvantorkaman, and
  Xu]{tang2026bvb}
Yolo~Y. Tang, Daiki Shimada, Jiayue Meng, Jing Bi, Pinxin Liu, Yicheng Wang,
  Yunzhong Xiao, Zhangyun Tan, Zeliang Zhang, Chao Huang, Susan Liang,
  Qianxiang Shen, Luchuan Song, Ali Vosoughi, Mingqian Feng, Melika
  Filvantorkaman, and Chenliang Xu.
\newblock {BVB: Benchmarking Agentic Video Understanding via Programmatic
  Reconstruction in Blender}.
\newblock \emph{arXiv preprint arXiv:2609.15478}, 2026.

\bibitem[Teed and Deng(2020)]{teed2020raft}
Zachary Teed and Jia Deng.
\newblock {RAFT: Recurrent All-Pairs Field Transforms for Optical Flow}.
\newblock \emph{arXiv preprint arXiv:2003.12039}, 2020.

\bibitem[Theis et~al.(2022)Theis, Salimans, Hoffman, and
  Mentzer]{theis2022lossy}
L. Theis, T. Salimans, M.~D. Hoffman, and F. Mentzer.
\newblock {Lossy Compression with Gaussian Diffusion}.
\newblock \emph{arXiv preprint arXiv:2206.08889}, 2022.

\bibitem[Vaisman et~al.(2026)Vaisman, Ohayon, Manor, Elad, and
  Michaeli]{vaisman2026turboddcm}
A. Vaisman, G. Ohayon, H. Manor, M. Elad, and T. Michaeli.
\newblock {Turbo-DDCM: Fast and Flexible Zero-Shot Diffusion-Based Image
  Compression}.
\newblock In \emph{International Conference on Learning Representations
  (ICLR)}, 2026.
\newblock arXiv:2511.06424.

\bibitem[Venkataramanan et~al.(2024)Venkataramanan, Rizve, Carreira, Asano, and
  Avrithis]{venkataramanan2024walkingtours}
Shashanka Venkataramanan, Mamshad~Nayeem Rizve, Jo{\~a}o Carreira, Yuki~M.
  Asano, and Yannis Avrithis.
\newblock Is {ImageNet} worth 1 video? learning strong image encoders from 1
  long unlabelled video.
\newblock In \emph{International Conference on Learning Representations
  (ICLR)}, 2024.

\bibitem[Vinker et~al.(2022)Vinker, Pajouheshgar, Bo, Bachmann, Bermano,
  Cohen-Or, Zamir, and Shamir]{vinker2022clipasso}
Yael Vinker, Ehsan Pajouheshgar, Jessica~Y. Bo, Roman~Christian Bachmann,
  Amit~Haim Bermano, Daniel Cohen-Or, Amir Zamir, and Ariel Shamir.
\newblock {CLIPasso: Semantically-Aware Object Sketching}.
\newblock \emph{arXiv preprint arXiv:2202.05822}, 2022.

\bibitem[Wan et~al.(2025)Wan, Wang, Ai, Wen, Mao, Xie, Chen, Yu, Zhao, Yang,
  Zeng, Wang, Zhang, Zhou, Wang, Chen, Zhu, Zhao, Yan, Huang, Feng, Zhang, Li,
  Wu, Chu, Feng, Zhang, Sun, Fang, Wang, Gui, Weng, Shen, Lin, Wang, Wang,
  Zhou, Wang, Shen, Yu, Shi, Huang, Xu, Kou, Lv, Li, Liu, Wang, Zhang, Huang,
  Li, Wu, Liu, Pan, Zheng, Hong, Shi, Feng, Jiang, Han, Wu, and
  Liu]{wan2025wan}
Team Wan, Ang Wang, Baole Ai, Bin Wen, Chaojie Mao, Chen-Wei Xie, Di Chen,
  Feiwu Yu, Haiming Zhao, Jianxiao Yang, Jianyuan Zeng, Jiayu Wang, Jingfeng
  Zhang, Jingren Zhou, Jinkai Wang, Jixuan Chen, Kai Zhu, Kang Zhao, Keyu Yan,
  Lianghua Huang, Mengyang Feng, Ningyi Zhang, Pandeng Li, Pingyu Wu, Ruihang
  Chu, Ruili Feng, Shiwei Zhang, Siyang Sun, Tao Fang, Tianxing Wang, Tianyi
  Gui, Tingyu Weng, Tong Shen, Wei Lin, Wei Wang, Wei Wang, Wenmeng Zhou, Wente
  Wang, Wenting Shen, Wenyuan Yu, Xianzhong Shi, Xiaoming Huang, Xin Xu, Yan
  Kou, Yangyu Lv, Yifei Li, Yijing Liu, Yiming Wang, Yingya Zhang, Yitong
  Huang, Yong Li, You Wu, Yu Liu, Yulin Pan, Yun Zheng, Yuntao Hong, Yupeng
  Shi, Yutong Feng, Zeyinzi Jiang, Zhen Han, Zhi-Fan Wu, and Ziyu Liu.
\newblock {Wan: Open and Advanced Large-Scale Video Generative Models}.
\newblock \emph{arXiv preprint arXiv:2503.20314}, 2025.

\bibitem[Wang et~al.(2026)Wang, Gao, Hu, Li, Chen, Zhou, Yao, Lee, Timofte, and
  Shang]{wang2026videocoder}
Chaoyang Wang, Sicheng Gao, Junan Hu, Kunyang Li, Dongyang Chen, Yiyang Zhou,
  Huaxiu Yao, Yong~Jae Lee, Radu Timofte, and Yuzhang Shang.
\newblock {Video-Coder: Reinforcing Agentic Coding for Video Generation}.
\newblock \emph{arXiv preprint arXiv:2611.09894}, 2026.

\bibitem[Wang et~al.(2025{\natexlab{a}})Wang, Su, Kothandaraman, Huang,
  Hajiesmaili, and Sitaraman]{disco2025}
Lingdong Wang, Guan-Ming Su, Divya Kothandaraman, Tsung-Wei Huang, Mohammad
  Hajiesmaili, and Ramesh~K. Sitaraman.
\newblock {Low-Bitrate Video Compression through Semantic-Conditioned
  Diffusion}.
\newblock \emph{arXiv preprint arXiv:2512.00408}, 2025{\natexlab{a}}.

\bibitem[Wang et~al.(2025{\natexlab{b}})Wang, Zhou, Fathi, Darrell, and
  Schmid]{wang2025visuallexicon}
X. Wang, X. Zhou, A. Fathi, T. Darrell, and C. Schmid.
\newblock {Visual Lexicon: Rich Image Features in Language Space}.
\newblock In \emph{CVPR}, 2025{\natexlab{b}}.
\newblock arXiv:2412.06774.

\bibitem[Wang et~al.(2025{\natexlab{c}})Wang, Man, Li, Wang, Fan, and
  Zhao]{tgvc2025}
Zhitao Wang, Hengyu Man, Wenrui Li, Xingtao Wang, Xiaopeng Fan, and Debin Zhao.
\newblock {T-GVC: Trajectory-Guided Generative Video Coding at Ultra-Low
  Bitrates}.
\newblock \emph{arXiv preprint arXiv:2507.07633}, 2025{\natexlab{c}}.

\bibitem[Wen et~al.(2023)Wen, Jain, Kirchenbauer, Goldblum, Geiping, and
  Goldstein]{wen2023pez}
Y. Wen, N. Jain, J. Kirchenbauer, M. Goldblum, J. Geiping, and T. Goldstein.
\newblock {Hard Prompts Made Easy: Gradient-Based Discrete Optimization for
  Prompt Tuning and Discovery}.
\newblock In \emph{NeurIPS}, 2023.
\newblock arXiv:2302.03668.

\bibitem[Wiegand et~al.(2003)Wiegand, Sullivan, Bjontegaard, and
  Luthra]{wiegand2003h264}
T. Wiegand, G.~J. Sullivan, G. Bjontegaard, and A. Luthra.
\newblock Overview of the {H.264/AVC} video coding standard.
\newblock \emph{IEEE Trans. Circuits Syst. Video Technol.}, 13\penalty0
  (7):\penalty0 560--576, 2003.

\bibitem[Wu et~al.(2024)Wu, Liu, Tan, Hao, and Zhang]{wu2024promptus}
Jiangkai Wu, Liming Liu, Yunpeng Tan, Junlin Hao, and Xinggong Zhang.
\newblock {Promptus: Can Prompts Streaming Replace Video Streaming with Stable
  Diffusion}.
\newblock \emph{arXiv preprint arXiv:2405.20032}, 2024.

\bibitem[Xie et~al.(2026)Xie, Zhao, Li, Liu, Zhang, Liu, Hou, and
  Gong]{vibench2026}
Wulin Xie, Rui Zhao, Kecen Li, Xiujin Liu, Bokang Zhang, Zheng Liu, Xinwen Hou,
  and Chen Gong.
\newblock {VI-Bench: Benchmarking Prompt Inversion from AIGC Videos}.
\newblock \emph{arXiv preprint arXiv:2609.08079}, 2026.

\bibitem[Yin et~al.(2026)Yin, Ge, Wang, Wang, Li, Black, Darrell, Kanazawa, and
  Feng]{yin2026viga}
Shaofeng Yin, Jiaxin Ge, Zora~Zhiruo Wang, Chenyang Wang, Xiuyu Li, Michael~J.
  Black, Trevor Darrell, Angjoo Kanazawa, and Haiwen Feng.
\newblock {Vision-as-Inverse-Graphics Agent via Interleaved Multimodal
  Reasoning}.
\newblock \emph{arXiv preprint arXiv:2601.11109}, 2026.

\bibitem[Zhang et~al.(2018)Zhang, Isola, Efros, Shechtman, and
  Wang]{zhang2018lpips}
Richard Zhang, Phillip Isola, Alexei~A. Efros, Eli Shechtman, and Oliver Wang.
\newblock {The Unreasonable Effectiveness of Deep Features as a Perceptual
  Metric}.
\newblock \emph{arXiv preprint arXiv:1801.03924}, 2018.

\bibitem[Zhao et~al.(2023)Zhao, Gu, Wu, Zhang, Liu, Wu, Keppo, and
  Shou]{zhao2023motiondirector}
Rui Zhao, Yuchao Gu, Jay~Zhangjie Wu, David~Junhao Zhang, Jiawei Liu, Weijia
  Wu, Jussi Keppo, and Mike~Zheng Shou.
\newblock {MotionDirector: Motion Customization of Text-to-Video Diffusion
  Models}, 2023.

\end{thebibliography}
}

\clearpage
\appendix

\setcounter{dbltopnumber}{3}
\renewcommand{\dbltopfraction}{0.95}
\twocolumn[{\centering{\Large\textbf{Appendix}\par}\vspace{1.5em}
  \includegraphics[width=\linewidth]{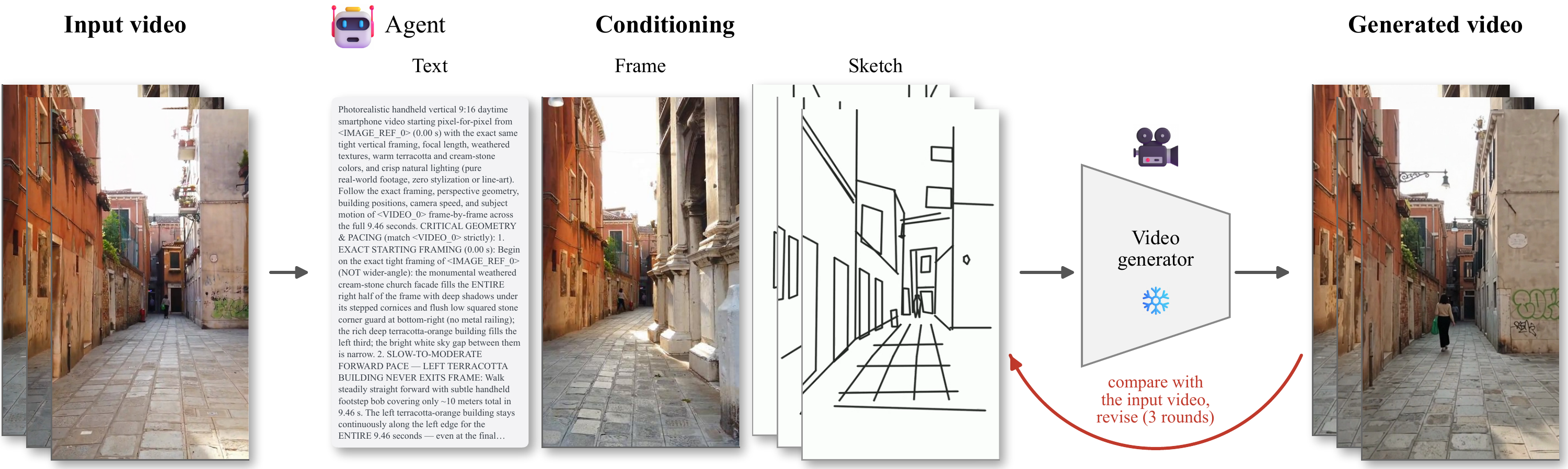}
  \captionof{figure}{\textbf{Overview of our method, on a street in Venice~\cite{venkataramanan2024walkingtours}.}
  Left: frames of the input video. Middle: the conditioning that the agent writes, a text prompt, one frame of the real video that it selected (its first frame), and a sketch.
  Right: the frozen video generator and the video it generates from the conditioning. In the prompt, \texttt{<IMAGE\_REF\_0>} stands for the frame and \texttt{<VIDEO\_0>} for the drawing.
  Red: the agent compares the generated video with the input video and revises its conditioning, over three rounds.}
  \label{fig:method}\par\vspace{1.5em}}]

We provide additional details about our method in \cref{sec:appendix-method} and about our video clips in \cref{sec:appendix-data}. We then give more reconstruction results in \cref{sec:appendix-results} and more compression results in \cref{sec:appendix-compression}. \Cref{sec:appendix-other} covers cost, licenses and AI assistants, and \cref{sec:appendix-instructions} shows the instructions that the agent receives.

\section{Method details}
\label{sec:appendix}
\label{sec:appendix-method}

\subsection{Agent rounds}
\label{sec:appendix-toolcalls}

In our method, an agent writes the inputs for a frozen video generator and improves them over three rounds (\cref{fig:method}).
The agent works in a folder that holds the real video file and extracted frames.
In each round, it writes inputs and runs one command, which renders the drawing and calls the generator. %
The command returns the generated video, along with side-by-side comparisons with the real one.
The agent watches the videos, and it usually also writes code to measure how the generated frames differ from the real ones.
It then writes a review of how the generated video differs from the real one, and uses it to revise the inputs for the next round.

On average, the scores improve over the three rounds, and the rounds that the agent chose have the best scores (\cref{tab:roundscores}).

\begin{table}[h]
  \centering
  \caption{\textbf{Scores in each round.}
  Means over the 120 agent runs behind \cref{tab:sav}. Best in bold.}
  \label{tab:roundscores}
  \footnotesize
  \setlength{\tabcolsep}{4pt}
  \begin{tabular}{@{}lcccc@{}}
    \toprule
     & Round 1 & Round 2 & Round 3 & Chosen round \\
\midrule
DreamSim $\downarrow$ & 0.344 & 0.307 & 0.303 & \textbf{0.287} \\
RAFT flow error $\downarrow$ & 5.60 & 5.46 & 5.34 & \textbf{5.23} \\
 
    \bottomrule
  \end{tabular}
\end{table}

\begin{figure*}[tp]
  \centering
  \includegraphics[width=\linewidth]{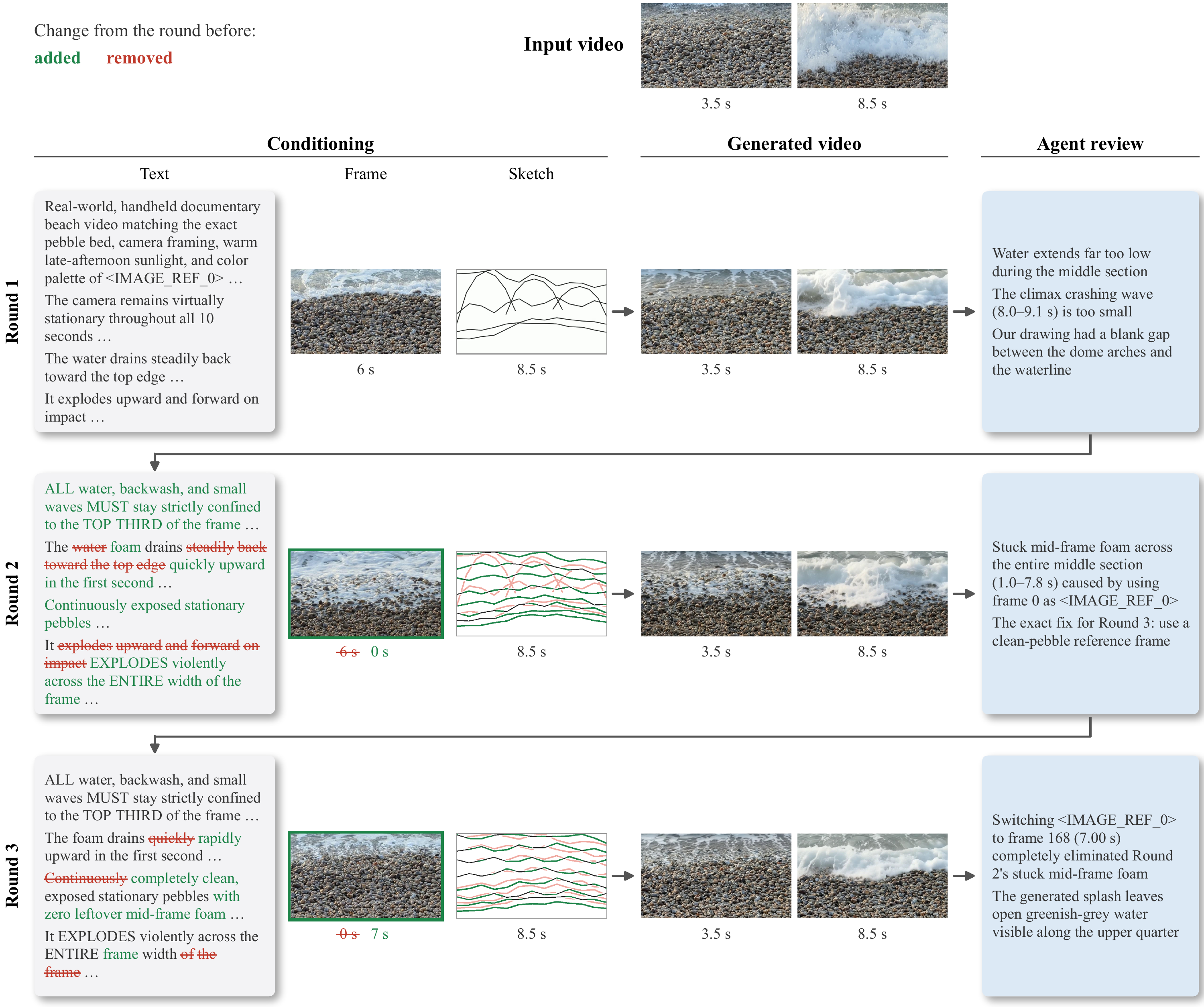}
  \caption{\textbf{How the agent revises its inputs over three rounds.}
  Each row is one round: the inputs, the generated video, and the agent's review. Green marks what the agent added since the round before, and red what it removed.}
  \label{fig:rounds}
\end{figure*}

\Cref{fig:rounds} shows how the inputs change in one run.
After round 1, the agent selects the first frame, but the water foam is not corrected in the generated video, so the agent selects a frame with bare pebbles for round 3.

\subsection{Inputs to the video generator}
\label{sec:appendix-postprocessing}
\emph{Input format for the video generator.}
We pass the rendered drawing/sketch as \texttt{<VIDEO\_0>} and the selected frame as a reference image, \texttt{<IMAGE\_REF\_0>}, with one sentence that gives its timestamp.
When the agent does not write a text prompt, Omni receives one fixed sentence in its place.

\emph{Clip length.}
Omni generates at most 10\,s when it receives both a start frame and a selected frame, so we use 10\,s for every clip and every chunk of the long videos.

\emph{Combining inputs.}
We combine inputs from separate runs only for text + frame and text + sketch (e.g., \cref{tab:sav}) and for text + three.js (e.g., \cref{tab:threejs}).
Here, we use the text prompt from the text run and the frame or drawing from the run that uses only that input.

\subsection{Selected frames and sketches}
\label{sec:appendix-picks}
\label{sec:appendix-drawings}
The agent may select any frame of the clip. We limit it to one frame per 10\,s of video for simplicity, but our method does not require this.
On the 30 SA-V clips, its median choice is near the middle of the clip.
With a sketch only, the agent draws 177 lines per clip on average (9.4\,KB), and nearly all of them move. With all three inputs, it draws 60 lines on average (6.8\,KB), and its text prompts are shorter than with text only (2.4 instead of 4.0\,KB). All sizes are after compression.
In 17 of 30 runs with a sketch only, and 14 of 30 with all three inputs, the agent opts to call a standard edge or contour detector (such as Canny edge in OpenCV).

\section{Video clips}
\label{sec:appendix-data}

\begin{table*}[tp]
  \centering
  \caption{\textbf{Results on our five private clips.}
  Top: our method with each set of inputs, with the best in bold for each clip. Below: our smaller files (JPEG 10) and the codecs.
  Bottom: how many of 20 participants chose the codec over ours (majority in bold).}
  \label{tab:own}
  \footnotesize
  \setlength{\tabcolsep}{3.4pt}
  \renewcommand{\arraystretch}{0.76}
  \setlength{\aboverulesep}{0.25ex}\setlength{\belowrulesep}{0.5ex}
  \begin{tabular}{@{}lcccccccccccc@{}}
    \toprule
    & \multicolumn{6}{c}{DreamSim $\downarrow$} & \multicolumn{6}{c}{RAFT flow error $\downarrow$} \\
\cmidrule(lr){2-7}\cmidrule(l){8-13}
 & Wheel & Sushi & Waves & Festival & Plaza & Mean & Wheel & Sushi & Waves & Festival & Plaza & Mean \\
\midrule
Text & 0.260 & 0.272 & 0.305 & 0.190 & 0.280 & 0.261 & 3.71 & 3.37 & 2.92 & 0.98 & 11.16 & 4.43 \\
Frame & 0.124 & 0.315 & 0.188 & 0.110 & 0.321 & 0.211 & 3.46 & 4.34 & 3.24 & 0.88 & 14.63 & 5.31 \\
Sketch & 0.313 & 0.368 & 0.386 & 0.321 & 0.503 & 0.378 & 3.59 & 2.68 & 3.79 & 0.84 & 14.88 & 5.15 \\
three.js & 0.341 & 0.309 & 0.340 & 0.234 & 0.294 & 0.304 & 4.39 & 2.85 & 3.73 & 0.64 & 9.10 & 4.14 \\
Blender & 0.269 & 0.343 & 0.246 & 0.254 & 0.356 & 0.294 & 3.31 & 3.01 & 3.11 & 0.61 & 9.99 & 4.01 \\
Text + sketch & 0.234 & 0.267 & 0.201 & 0.176 & 0.242 & 0.224 & 2.96 & 2.84 & \textbf{2.59} & 0.56 & 10.19 & 3.83 \\
Text + three.js & 0.279 & 0.255 & 0.234 & 0.163 & 0.230 & 0.232 & 4.36 & 3.01 & 2.77 & 0.75 & 12.29 & 4.63 \\
Text + Blender & 0.282 & 0.241 & 0.227 & 0.174 & 0.234 & 0.232 & 3.54 & \textbf{1.89} & 2.99 & 0.55 & 7.94 & \textbf{3.38} \\
Text + frame & \textbf{0.122} & \textbf{0.124} & 0.095 & 0.093 & 0.201 & \textbf{0.127} & 3.82 & 2.41 & 2.68 & 0.73 & 9.07 & 3.74 \\
Text + frame + sketch & 0.135 & 0.149 & 0.122 & \textbf{0.067} & 0.191 & 0.133 & 3.56 & 2.71 & 2.90 & 0.55 & 12.01 & 4.34 \\
Text + frame + three.js & 0.262 & 0.200 & 0.136 & 0.105 & \textbf{0.174} & 0.176 & 3.48 & 2.37 & 3.19 & 0.70 & \textbf{7.79} & 3.50 \\
Text + frame + Blender & 0.179 & 0.161 & \textbf{0.094} & 0.077 & 0.201 & 0.142 & \textbf{2.76} & 2.82 & 2.59 & \textbf{0.53} & 8.91 & 3.52 \\
\addlinespace
Text + frame + sketch, JPEG 10 & 0.132 & 0.184 & 0.204 & 0.110 & 0.231 & 0.172 & 3.59 & 2.58 & 3.30 & 0.69 & 14.60 & 4.95 \\
Text + frame + three.js, JPEG 10 & 0.202 & 0.235 & 0.170 & 0.103 & 0.158 & 0.174 & 3.28 & 2.68 & 3.19 & 0.98 & 8.39 & 3.70 \\
Text + frame + Blender, JPEG 10 & 0.210 & 0.184 & 0.176 & 0.089 & 0.192 & 0.170 & 3.12 & 2.52 & 3.01 & 0.53 & 7.38 & 3.31 \\
AV1, CRF 63 & 0.146 & 0.101 & 0.102 & 0.065 & 0.123 & 0.107 & 1.33 & 1.06 & 2.10 & 0.24 & 1.24 & 1.19 \\
AV1, 1\,kbit/s, QP 61--63 & 0.260 & 0.269 & 0.177 & 0.251 & 0.264 & 0.244 & 1.52 & 1.57 & 2.24 & 0.36 & 1.57 & 1.45 \\
HEVC, CRF 51 & 0.334 & 0.296 & 0.228 & 0.310 & 0.333 & 0.300 & 2.70 & 2.45 & 2.85 & 0.46 & 3.33 & 2.36 \\
H.264, CRF 51 & 0.283 & 0.376 & 0.227 & 0.298 & 0.352 & 0.307 & 3.22 & 3.42 & 2.68 & 0.51 & 7.06 & 3.38 \\
H.264, 1\,kbit/s & 0.914 & 1.000 & 0.757 & 0.946 & 0.871 & 0.898 & 10.76 & 5.68 & 4.45 & 10.88 & 15.88 & 9.53 \\
\midrule
& \multicolumn{6}{c}{LPIPS $\downarrow$} & \multicolumn{6}{c}{tOF $\downarrow$} \\
\cmidrule(lr){2-7}\cmidrule(l){8-13}
 & Wheel & Sushi & Waves & Festival & Plaza & Mean & Wheel & Sushi & Waves & Festival & Plaza & Mean \\
\midrule
Text & 0.623 & 0.650 & 0.542 & 0.569 & 0.669 & 0.611 & 4.52 & 3.63 & 2.70 & 1.01 & 10.22 & 4.42 \\
Frame & 0.488 & 0.665 & 0.459 & 0.532 & 0.685 & 0.566 & 4.07 & 3.76 & 3.01 & 0.88 & 11.07 & 4.56 \\
Sketch & 0.637 & 0.667 & 0.628 & 0.599 & 0.732 & 0.653 & 4.49 & 2.70 & 3.58 & 0.96 & 11.97 & 4.74 \\
three.js & 0.652 & 0.686 & 0.579 & 0.553 & 0.702 & 0.635 & 4.94 & 3.16 & 3.18 & 0.72 & 8.49 & 4.10 \\
Blender & 0.649 & 0.670 & 0.530 & 0.569 & 0.682 & 0.620 & 4.25 & 2.63 & 2.82 & 0.68 & 8.57 & 3.79 \\
Text + sketch & 0.606 & 0.630 & 0.496 & 0.477 & 0.666 & 0.575 & 3.96 & 2.96 & \textbf{2.51} & 0.65 & 9.70 & 3.96 \\
Text + three.js & 0.683 & 0.667 & 0.503 & 0.485 & 0.679 & 0.603 & 4.88 & 3.13 & 2.60 & 0.79 & 10.51 & 4.38 \\
Text + Blender & 0.652 & 0.625 & 0.569 & 0.542 & 0.629 & 0.604 & 4.23 & \textbf{2.14} & 2.82 & 0.65 & 8.20 & \textbf{3.61} \\
Text + frame & 0.529 & \textbf{0.428} & \textbf{0.389} & 0.419 & 0.650 & 0.483 & 4.58 & 2.52 & 2.64 & 0.79 & 9.30 & 3.97 \\
Text + frame + sketch & \textbf{0.457} & 0.525 & 0.466 & \textbf{0.233} & 0.637 & \textbf{0.464} & 4.39 & 2.86 & 2.82 & \textbf{0.62} & 10.02 & 4.14 \\
Text + frame + three.js & 0.644 & 0.576 & 0.468 & 0.391 & \textbf{0.599} & 0.536 & 4.56 & 2.52 & 2.86 & 0.80 & \textbf{7.83} & 3.71 \\
Text + frame + Blender & 0.531 & 0.485 & 0.431 & 0.253 & 0.636 & 0.467 & \textbf{3.70} & 2.91 & 2.60 & 0.63 & 8.28 & 3.62 \\
\addlinespace
Text + frame + sketch, JPEG 10 & 0.483 & 0.538 & 0.499 & 0.335 & 0.668 & 0.505 & 4.48 & 2.76 & 3.27 & 0.74 & 12.28 & 4.70 \\
Text + frame + three.js, JPEG 10 & 0.582 & 0.596 & 0.479 & 0.312 & 0.595 & 0.513 & 4.26 & 2.87 & 2.96 & 1.00 & 8.03 & 3.82 \\
Text + frame + Blender, JPEG 10 & 0.540 & 0.579 & 0.507 & 0.305 & 0.630 & 0.512 & 4.05 & 2.58 & 2.77 & 0.63 & 7.46 & 3.50 \\
AV1, CRF 63 & 0.435 & 0.246 & 0.316 & 0.166 & 0.324 & 0.297 & 2.31 & 1.35 & 2.06 & 0.37 & 4.30 & 2.08 \\
AV1, 1\,kbit/s, QP 61--63 & 0.694 & 0.534 & 0.555 & 0.446 & 0.556 & 0.557 & 2.66 & 2.10 & 2.21 & 0.47 & 6.24 & 2.74 \\
HEVC, CRF 51 & 0.665 & 0.540 & 0.601 & 0.499 & 0.588 & 0.579 & 3.35 & 2.68 & 2.38 & 0.53 & 6.69 & 3.13 \\
H.264, CRF 51 & 0.631 & 0.520 & 0.644 & 0.520 & 0.580 & 0.579 & 3.70 & 3.32 & 2.43 & 0.56 & 7.96 & 3.59 \\
H.264, 1\,kbit/s & 0.969 & 0.918 & 0.989 & 0.871 & 0.843 & 0.918 & 4.55 & 3.77 & 2.40 & 0.58 & 11.26 & 4.51 \\
\midrule
& \multicolumn{6}{c}{DISTS $\downarrow$} & \multicolumn{6}{c}{Size (KB)} \\
\cmidrule(lr){2-7}\cmidrule(l){8-13}
 & Wheel & Sushi & Waves & Festival & Plaza & Mean & Wheel & Sushi & Waves & Festival & Plaza & Mean \\
\midrule
Text & 0.237 & 0.204 & 0.281 & 0.185 & 0.226 & 0.227 & 2.7 & 4.6 & 2.7 & 4.4 & 4.1 & 3.7 \\
Frame & \textbf{0.167} & 0.192 & 0.218 & 0.158 & 0.229 & 0.193 & 63.8 & 43.9 & 55.7 & 53.2 & 48.6 & 53.0 \\
Sketch & 0.255 & 0.221 & 0.338 & 0.255 & 0.287 & 0.271 & 9.9 & 9.7 & 9.8 & 9.4 & 10.0 & 9.8 \\
three.js & 0.262 & 0.217 & 0.323 & 0.215 & 0.248 & 0.253 & 8.4 & 9.6 & 9.3 & 10.0 & 8.6 & 9.2 \\
Blender & 0.269 & 0.242 & 0.285 & 0.201 & 0.267 & 0.253 & 8.4 & 9.8 & 9.6 & 10.0 & 9.6 & 9.5 \\
Text + sketch & 0.227 & 0.190 & 0.269 & 0.176 & 0.228 & 0.218 & 12.6 & 14.3 & 12.5 & 13.7 & 14.0 & 13.4 \\
Text + three.js & 0.271 & 0.201 & 0.283 & 0.175 & 0.237 & 0.233 & 11.0 & 14.1 & 11.9 & 14.3 & 12.7 & 12.8 \\
Text + Blender & 0.259 & 0.212 & 0.281 & 0.195 & 0.227 & 0.235 & 9.0 & 9.9 & 9.9 & 10.0 & 9.7 & 9.7 \\
Text + frame & 0.176 & \textbf{0.121} & \textbf{0.177} & 0.128 & 0.216 & \textbf{0.163} & 66.4 & 48.5 & 58.3 & 57.5 & 52.6 & 56.7 \\
Text + frame + sketch & 0.177 & 0.142 & 0.197 & \textbf{0.102} & 0.204 & 0.164 & 73.2 & 55.7 & 70.4 & 61.0 & 56.5 & 63.3 \\
Text + frame + three.js & 0.273 & 0.171 & 0.205 & 0.143 & 0.199 & 0.198 & 71.9 & 52.2 & 67.0 & 61.1 & 56.7 & 61.8 \\
Text + frame + Blender & 0.207 & 0.132 & 0.186 & 0.106 & \textbf{0.198} & 0.166 & 73.0 & 52.3 & 76.9 & 61.4 & 63.1 & 65.4 \\
\addlinespace
Text + frame + sketch, JPEG 10 & 0.192 & 0.150 & 0.231 & 0.131 & 0.218 & 0.184 & 25.4 & 22.1 & 26.8 & 22.1 & 21.1 & 23.5 \\
Text + frame + three.js, JPEG 10 & 0.226 & 0.184 & 0.211 & 0.121 & 0.192 & 0.187 & 24.1 & 21.2 & 25.3 & 22.5 & 21.3 & 22.9 \\
Text + frame + Blender, JPEG 10 & 0.210 & 0.168 & 0.234 & 0.125 & 0.206 & 0.189 & 25.3 & 20.6 & 30.1 & 22.4 & 22.6 & 24.2 \\
AV1, CRF 63 & 0.180 & 0.121 & 0.185 & 0.102 & 0.192 & 0.156 & 119.6 & 84.0 & 101.2 & 83.4 & 99.4 & 97.5 \\
AV1, 1\,kbit/s, QP 61--63 & 0.254 & 0.238 & 0.299 & 0.229 & 0.275 & 0.259 & 58.2 & 29.4 & 41.7 & 25.2 & 39.4 & 38.8 \\
HEVC, CRF 51 & 0.258 & 0.243 & 0.305 & 0.238 & 0.280 & 0.265 & 48.6 & 29.8 & 35.8 & 19.4 & 36.6 & 34.0 \\
H.264, CRF 51 & 0.271 & 0.266 & 0.329 & 0.276 & 0.292 & 0.287 & 61.2 & 51.6 & 48.9 & 25.6 & 76.7 & 52.8 \\
H.264, 1\,kbit/s & 0.815 & 0.860 & 0.707 & 0.851 & 0.771 & 0.801 & 6.5 & 5.5 & 5.6 & 5.3 & 12.4 & 7.1 \\
\midrule
& \multicolumn{6}{c}{Participants choosing the codec over ours, overall (of 20)} & \multicolumn{6}{c}{Participants choosing the codec over ours, motion (of 20)} \\
\cmidrule(lr){2-7}\cmidrule(l){8-13}
 & Wheel & Sushi & Waves & Festival & Plaza & Mean & Wheel & Sushi & Waves & Festival & Plaza & Mean \\
\midrule
HEVC, CRF 48--51 & 9 & 7 & 5 & 6 & 5 & 6.4 & \textbf{14} & 3 & 4 & 6 & 5 & 6.4 \\
AV1, 1\,kbit/s, QP 61--63 & \textbf{13} & 3 & 5 & 9 & 7 & 7.4 & \textbf{13} & 9 & 8 & \textbf{12} & 8 & 10.0 \\
AV1, half resolution & 9 & \textbf{11} & 6 & \textbf{13} & 4 & 8.6 & \textbf{13} & 8 & 7 & \textbf{12} & 8 & 9.6 \\
 
    \bottomrule
  \end{tabular}
\end{table*}

\begin{table}[t]
  \centering
  \caption{\textbf{The real video as input to the generator,} compared with our text+frame+sketch conditioning. Mean over 29 SA-V clips (1 of the total 30 was refused by Omni) and our 5 private clips. Lower is closer to the input.}
  \label{tab:realinput}
  \footnotesize
  \setlength{\tabcolsep}{4pt}
  \begin{tabular}{@{}lcccc@{}}
    \toprule
    Input & DreamSim $\downarrow$ & LPIPS $\downarrow$ & RAFT $\downarrow$ & tOF $\downarrow$ \\
    \midrule
    \multicolumn{5}{@{}l}{\emph{public}} \\
Real video & 0.041 & 0.161 & 1.12 & 1.03 \\
Text + frame + sketch & 0.159 & 0.467 & 4.94 & 3.26 \\
\midrule
\multicolumn{5}{@{}l}{\emph{private}} \\
Real video & 0.034 & 0.197 & 0.88 & 1.29 \\
Text + frame + sketch & 0.133 & 0.464 & 4.34 & 4.14 \\
 
    \bottomrule
  \end{tabular}
\end{table}

\begin{table*}[t]
  \centering
  \caption{\textbf{More generations bring the appearance closer.} Mean over five new videos per run, with all three inputs. Lower is closer.}
  \label{tab:search}
  \footnotesize
  \setlength{\tabcolsep}{3.4pt}
  \begin{tabular}{@{}lcccccccccccc@{}}
    \toprule
    & \multicolumn{6}{c}{DreamSim $\downarrow$} & \multicolumn{6}{c}{RAFT $\downarrow$} \\
    \cmidrule(lr){2-7} \cmidrule(l){8-13}
    & Wheel & Sushi & Waves & Festival & Plaza & Mean & Wheel & Sushi & Waves & Festival & Plaza & Mean \\
    \midrule
    3 rounds & 0.132 & 0.148 & 0.119 & 0.071 & 0.194 & 0.133 & \textbf{3.20} & \textbf{2.44} & 2.86 & \textbf{0.56} & 10.56 & 3.92 \\
Up to 30 generations & \textbf{0.119} & \textbf{0.132} & \textbf{0.096} & \textbf{0.067} & \textbf{0.165} & \textbf{0.116} & 3.49 & 2.48 & \textbf{2.61} & 0.60 & \textbf{9.49} & \textbf{3.73} \\
 
    \bottomrule
  \end{tabular}
\end{table*}

\begin{table*}[t]
  \centering
  \caption{\textbf{Two generators with the same conditioning.} Mean over the 30 SA-V clips, $\pm$ the standard error. Lower is closer. Omni generates at 360p and Pika at 480p.}
  \label{tab:pikasav}
  \footnotesize
  \setlength{\tabcolsep}{3pt}
  \begin{tabular}{@{}lcccccccccc@{}}
    \toprule
    & \multicolumn{2}{c}{DreamSim} & \multicolumn{2}{c}{LPIPS} & \multicolumn{2}{c}{DISTS} & \multicolumn{2}{c}{RAFT} & \multicolumn{2}{c}{tOF} \\
    \cmidrule(lr){2-3} \cmidrule(lr){4-5} \cmidrule(lr){6-7} \cmidrule(lr){8-9} \cmidrule(l){10-11}
    Inputs & Omni & Pika & Omni & Pika & Omni & Pika & Omni & Pika & Omni & Pika \\
    \midrule
    Text & 0.271{\tiny${\pm}$0.009} & 0.302{\tiny${\pm}$0.011} & 0.621{\tiny${\pm}$0.009} & 0.655{\tiny${\pm}$0.011} & 0.221{\tiny${\pm}$0.005} & 0.235{\tiny${\pm}$0.007} & 5.18{\tiny${\pm}$0.86} & 5.75{\tiny${\pm}$0.99} & 3.62{\tiny${\pm}$0.47} & 4.04{\tiny${\pm}$0.58} \\
Frame & 0.263{\tiny${\pm}$0.020} & 0.289{\tiny${\pm}$0.015} & 0.590{\tiny${\pm}$0.017} & 0.618{\tiny${\pm}$0.020} & 0.204{\tiny${\pm}$0.009} & 0.219{\tiny${\pm}$0.008} & 6.20{\tiny${\pm}$0.94} & 7.37{\tiny${\pm}$0.95} & 3.86{\tiny${\pm}$0.47} & 4.30{\tiny${\pm}$0.47} \\
Sketch & 0.481{\tiny${\pm}$0.019} & 0.473{\tiny${\pm}$0.021} & 0.713{\tiny${\pm}$0.015} & 0.668{\tiny${\pm}$0.016} & 0.288{\tiny${\pm}$0.009} & 0.299{\tiny${\pm}$0.012} & 5.02{\tiny${\pm}$0.96} & 4.95{\tiny${\pm}$1.00} & 3.25{\tiny${\pm}$0.46} & 3.31{\tiny${\pm}$0.49} \\
Text + sketch & 0.253{\tiny${\pm}$0.010} & 0.253{\tiny${\pm}$0.011} & 0.582{\tiny${\pm}$0.013} & 0.563{\tiny${\pm}$0.015} & 0.211{\tiny${\pm}$0.006} & 0.213{\tiny${\pm}$0.008} & 4.70{\tiny${\pm}$0.87} & 4.60{\tiny${\pm}$0.92} & 3.27{\tiny${\pm}$0.47} & 3.10{\tiny${\pm}$0.47} \\
Text + frame & 0.184{\tiny${\pm}$0.013} & 0.171{\tiny${\pm}$0.014} & 0.532{\tiny${\pm}$0.020} & 0.516{\tiny${\pm}$0.021} & 0.178{\tiny${\pm}$0.008} & 0.173{\tiny${\pm}$0.008} & 5.42{\tiny${\pm}$0.90} & 5.70{\tiny${\pm}$0.97} & 3.70{\tiny${\pm}$0.48} & 3.72{\tiny${\pm}$0.52} \\
Text + frame + sketch & 0.159{\tiny${\pm}$0.014} & 0.135{\tiny${\pm}$0.012} & 0.472{\tiny${\pm}$0.023} & 0.439{\tiny${\pm}$0.023} & 0.162{\tiny${\pm}$0.009} & 0.152{\tiny${\pm}$0.008} & 5.02{\tiny${\pm}$0.97} & 4.77{\tiny${\pm}$0.93} & 3.37{\tiny${\pm}$0.50} & 3.23{\tiny${\pm}$0.48} \\
 
    \bottomrule
  \end{tabular}
\end{table*}

\subsection{Selecting public video clips}
\label{sec:appendix-clips}
We filter the 155 videos of the SA-V~\cite{ravi2024sam2} validation set before running our reconstruction method.
We keep a video if it has 10\,s without a scene cut, and if it includes a moving object that is visible in at least half of the annotated frames.
To count as visible, the bounding box of an object needs to cover at least 0.3\% of the frame.
We drop videos that are too dark, square, or whose camera motion could not be measured.
We also exclude videos where a child is the subject, a face is clearly visible, or text is overlaid on the video. This filtering was done with Claude Opus 5.5.
From this set we draw 30 at random balancing clips with (16) and without (14) people. All results in this paper use the full set of 30, except where a table or figure states fewer due to video generator refusals.

The video IDs of the clips with people are 006114, 006941, 011944, 012436, 023216, 028375 (1\,s), 031547, 032124, 035048, 038835 (7\,s), 040468, 043309, 044945 (8\,s), 046266, 051339, 054595. The IDs of the clips without people are 003501 (2\,s), 006493, 013314, 017083 (2\,s), 018669, 033781 (5\,s), 033991, 040885 (2\,s), 042472, 043117 (3\,s), 045606, 045706, 046625, 052955. Each clip is the first 10\,s of the video, or starts at the time in parentheses.

For longer videos we also use one clip from the Pexels stock video dataset \cite{pexels7030396}.
We use its first 30\,s from the second frame on, since the first frame has different colors, at 24\,fps and scaled it to $640\times360$.

\subsection{Private clips}
\label{sec:appendix-filmed}
We filmed the five private clips ourselves. None were posted online before December 2026. These include
a wooden water wheel turning in the snow, a sushi counter, waves on a pebble beach, men cooking in large pans at an Italian festival, and a walk across a plaza.
The plaza is the only one that contains significant camera motion.
 \cref{fig:teaser} shows a second recording of the wooden water wheel from another position. This is a qualitative example, and we do not count it among the five private clips.

\begin{figure*}[t]
  \centering
  \includegraphics[width=\linewidth]{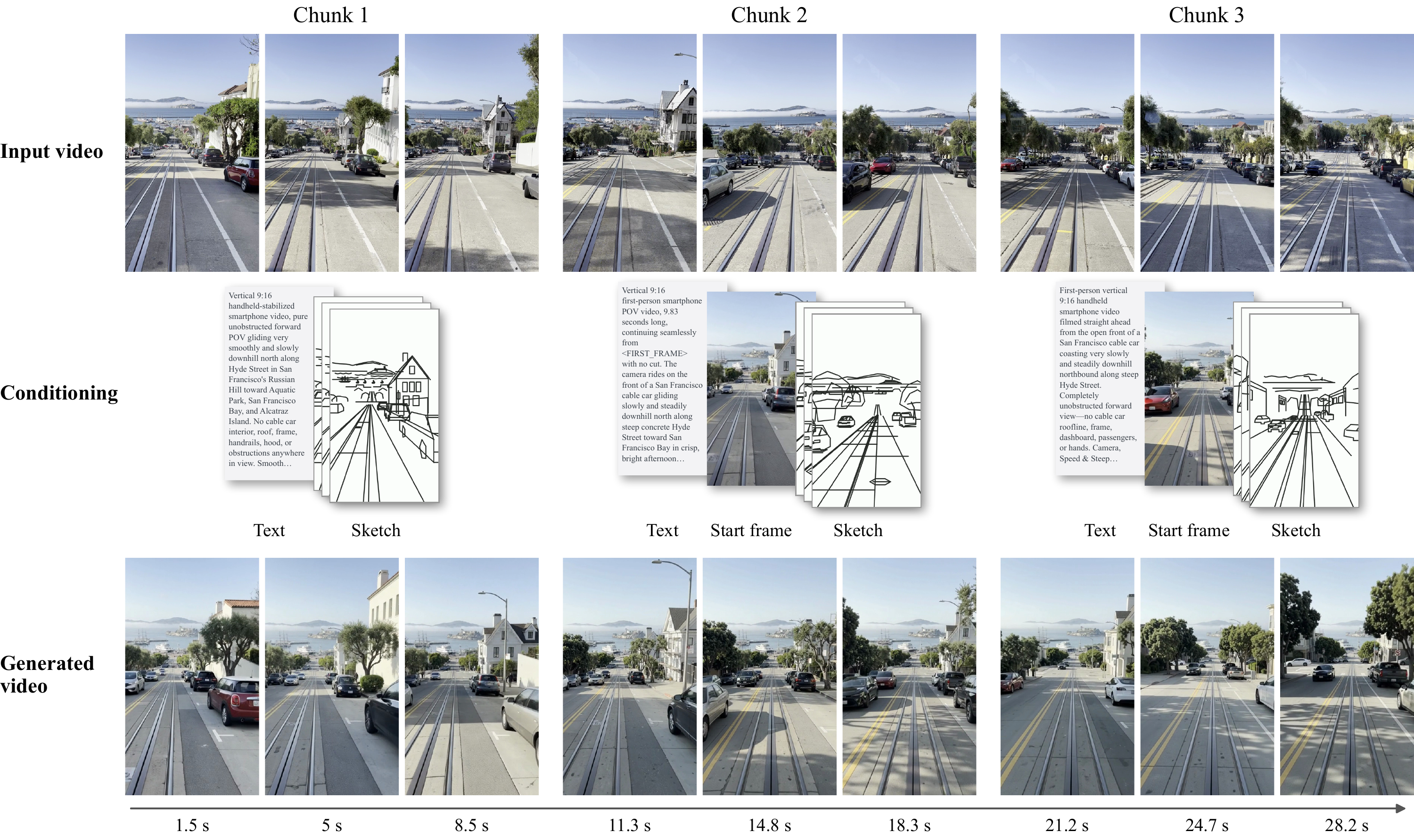}
  \caption{\textbf{Generating long videos chunk by chunk.}
  Top: a 30\,s cable-car ride in San Francisco. Middle: the text and sketch that the agent writes for each 10\,s chunk. Bottom: the generated video. Each chunk also starts from the last generated frame of the chunk before.
  }
  \label{fig:longtake}
\end{figure*}

One of the long video clips showing a ride on the cable cars in San Francisco  was also recorded by the authors and never posted online before December 2026 (see \cref{fig:longtake}).

\section{Additional reconstruction results}
\label{sec:appendix-results}

\begin{table*}[t]
  \centering
  \caption{\textbf{Three agents on our five private clips.} Mean over clips, $\pm$ the standard error. Lower is closer, best agent in bold.}
  \label{tab:agentsown}
  \footnotesize
  \setlength{\tabcolsep}{4pt}
  \begin{tabular}{@{}lcccccc@{}}
    \toprule
    & \multicolumn{3}{c}{DreamSim $\downarrow$} & \multicolumn{3}{c}{RAFT flow error $\downarrow$} \\
    \cmidrule(lr){2-4}\cmidrule(lr){5-7}
    Inputs & 3.8 Flash & Hydrogen & Neon & 3.8 Flash & Hydrogen & Neon \\
    \midrule
    Text & 0.306{\tiny${\pm}$0.031} & 0.270{\tiny${\pm}$0.013} & \textbf{0.261}{\tiny${\pm}$0.019} & 5.09{\tiny${\pm}$2.68} & 4.75{\tiny${\pm}$1.93} & \textbf{4.43}{\tiny${\pm}$1.75} \\
Frame & 0.267{\tiny${\pm}$0.042} & 0.218{\tiny${\pm}$0.041} & \textbf{0.211}{\tiny${\pm}$0.045} & 6.13{\tiny${\pm}$2.35} & 6.58{\tiny${\pm}$2.43} & \textbf{5.31}{\tiny${\pm}$2.40} \\
Sketch & 0.481{\tiny${\pm}$0.055} & 0.399{\tiny${\pm}$0.031} & \textbf{0.378}{\tiny${\pm}$0.034} & 5.25{\tiny${\pm}$2.70} & \textbf{4.78}{\tiny${\pm}$2.50} & 5.15{\tiny${\pm}$2.49} \\
Text + sketch & 0.297{\tiny${\pm}$0.029} & 0.251{\tiny${\pm}$0.020} & \textbf{0.224}{\tiny${\pm}$0.016} & 5.01{\tiny${\pm}$2.56} & \textbf{3.69}{\tiny${\pm}$1.56} & 3.83{\tiny${\pm}$1.65} \\
Text + frame & 0.161{\tiny${\pm}$0.029} & 0.142{\tiny${\pm}$0.019} & \textbf{0.127}{\tiny${\pm}$0.020} & 5.29{\tiny${\pm}$2.69} & 4.32{\tiny${\pm}$1.96} & \textbf{3.74}{\tiny${\pm}$1.42} \\
Text + frame + sketch & 0.183{\tiny${\pm}$0.035} & 0.146{\tiny${\pm}$0.029} & \textbf{0.133}{\tiny${\pm}$0.020} & 4.65{\tiny${\pm}$2.16} & 4.63{\tiny${\pm}$2.50} & \textbf{4.34}{\tiny${\pm}$1.98} \\
 
    \bottomrule
  \end{tabular}
\end{table*}

\begin{figure*}[tp]
  \centering
  \includegraphics[width=\linewidth]{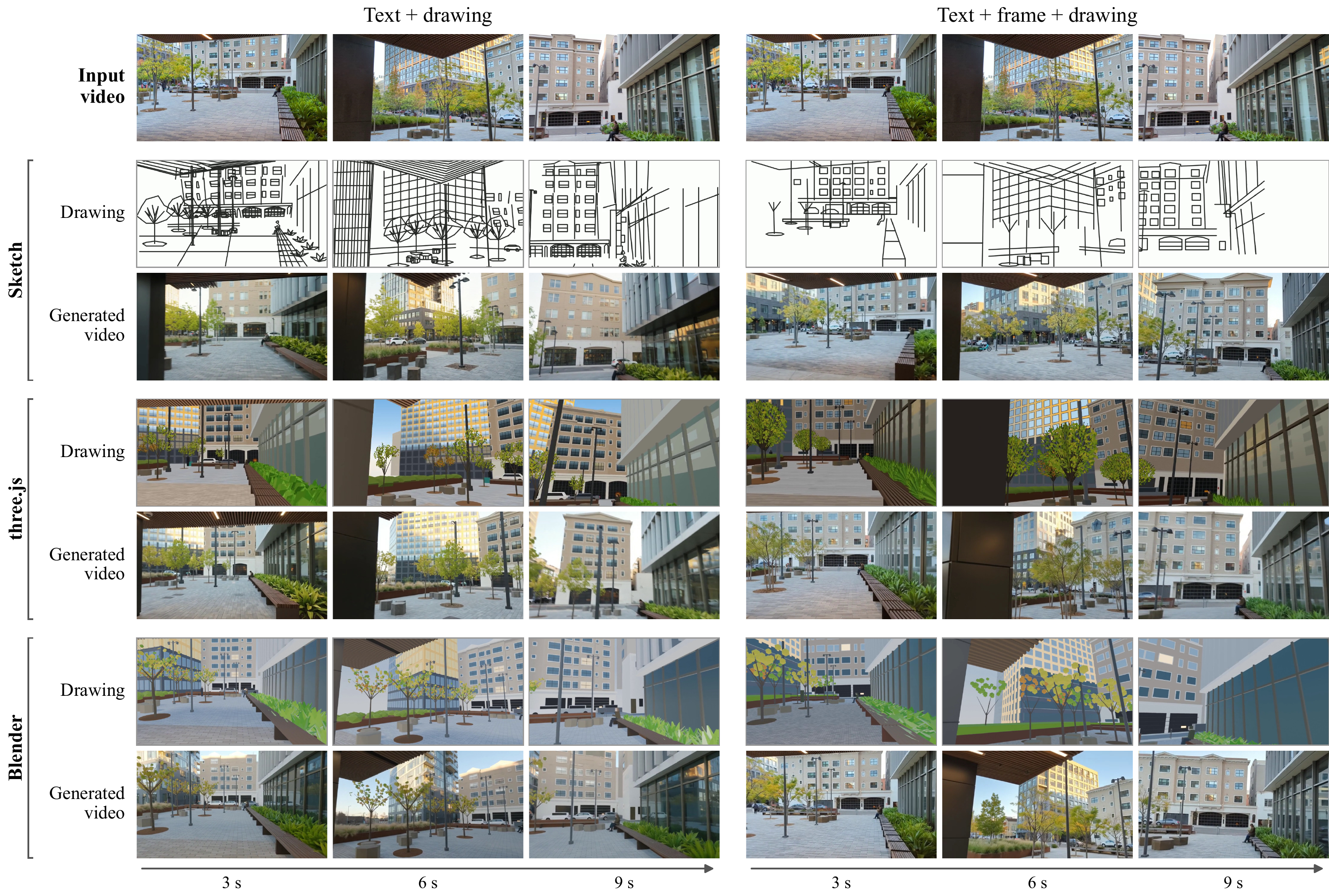}
  \caption{\textbf{Comparing sketch to 3D conditioning.}
  Top row: our private clip of a plaza.
  Left: without a frame, the generated videos follow the layout of the scene.
  Right: with a frame, all three look closer to the input video.}
  \label{fig:drawingkinds}
\end{figure*}

\begin{table}[h]
  \centering
  \caption{\textbf{Sketch against three.js scene.} Mean over the 30 SA-V clips, $\pm$ the standard error. Lower is closer.}
  \label{tab:threejs}
  \footnotesize
  \setlength{\tabcolsep}{1.6pt}
  \begin{tabular}{@{}lcccc@{}}
    \toprule
    Inputs & DreamSim & LPIPS & RAFT & tOF \\
    \midrule
    Text & 0.271{\tiny${\pm}$0.009} & 0.621{\tiny${\pm}$0.009} & 5.18{\tiny${\pm}$0.86} & 3.62{\tiny${\pm}$0.47} \\
Sketch & 0.481{\tiny${\pm}$0.019} & 0.713{\tiny${\pm}$0.015} & 5.02{\tiny${\pm}$0.96} & 3.25{\tiny${\pm}$0.46} \\
three.js & 0.343{\tiny${\pm}$0.014} & 0.645{\tiny${\pm}$0.011} & 4.73{\tiny${\pm}$0.93} & 3.28{\tiny${\pm}$0.50} \\
Text + sketch & 0.253{\tiny${\pm}$0.010} & 0.582{\tiny${\pm}$0.013} & 4.70{\tiny${\pm}$0.87} & 3.27{\tiny${\pm}$0.47} \\
Text + three.js & 0.279{\tiny${\pm}$0.011} & 0.603{\tiny${\pm}$0.011} & 4.86{\tiny${\pm}$0.96} & 3.53{\tiny${\pm}$0.52} \\
\midrule
Text + frame + sketch & 0.159{\tiny${\pm}$0.014} & 0.472{\tiny${\pm}$0.023} & 5.02{\tiny${\pm}$0.97} & 3.37{\tiny${\pm}$0.50} \\
Text + frame + three.js & 0.176{\tiny${\pm}$0.013} & 0.513{\tiny${\pm}$0.019} & 4.87{\tiny${\pm}$0.89} & 3.40{\tiny${\pm}$0.50} \\
 
    \bottomrule
  \end{tabular}
\end{table}

\begin{table}[t]
  \centering
  \caption{\textbf{Physics-IQ without the first frame.} Same scenarios and scores as in \cref{tab:physiq}. Best in bold.}
  \label{tab:physiqnoframe}
  \scriptsize
  \setlength{\tabcolsep}{2pt}
  \begin{tabular}{@{}lccccc@{}}
    \toprule
    & & \multicolumn{3}{c}{IoU $\uparrow$} & \\
    \cmidrule(lr){3-5}
    Inputs & Score $\uparrow$ & Spatial & Spatiotemp. & Weighted & MSE $\downarrow$ \\
    \midrule
    Text & 39.9{\tiny${\pm}$3.1} & 0.327 & 0.517 & 0.206 & 31.69 \\
Text + frame & 61.1{\tiny${\pm}$3.9} & 0.538 & 0.522 & 0.365 & 7.11 \\
Text + sketch & 58.9{\tiny${\pm}$2.7} & 0.570 & \textbf{0.595} & 0.386 & 26.50 \\
Text + frame + sketch & \textbf{71.0}{\tiny${\pm}$3.6} & \textbf{0.641} & 0.595 & \textbf{0.453} & \textbf{5.88} \\
 
    \bottomrule
  \end{tabular}
\end{table}

\begin{table*}[t]
  \centering
  \caption{\textbf{Three long videos reconstructed in chunks of 10\,s.} Lower is closer, best in bold.}
  \label{tab:longvideos}
  \footnotesize
  \begin{tabular}{@{}lcccccc@{}}
    \toprule
    & \multicolumn{2}{c}{Cable-car ride, 29.5\,s} & \multicolumn{2}{c}{Horse, 30\,s} & \multicolumn{2}{c}{Venice, 30\,s} \\
    \cmidrule(lr){2-3}\cmidrule(lr){4-5}\cmidrule(l){6-7}
    Inputs & DreamSim $\downarrow$ & RAFT $\downarrow$ & DreamSim $\downarrow$ & RAFT $\downarrow$ & DreamSim $\downarrow$ & RAFT $\downarrow$ \\
    \midrule
    Text & 0.194 & \textbf{2.90} & 0.341 & 3.89 & 0.206 & 2.04 \\
Frame & 0.160 & 4.37 & 0.323 & 7.37 & 0.270 & 2.80 \\
Sketch & 0.320 & 3.93 & 0.436 & \textbf{2.85} & 0.430 & 1.97 \\
Text + sketch & 0.183 & 3.53 & 0.296 & 2.86 & 0.215 & 1.67 \\
Text + frame & \textbf{0.157} & 3.42 & 0.217 & 5.02 & \textbf{0.159} & 1.79 \\
Text + frame + sketch & 0.158 & 3.39 & \textbf{0.197} & 3.33 & 0.171 & \textbf{1.66} \\
 
    \bottomrule
  \end{tabular}
\end{table*}

\begin{figure*}[t]
  \centering
  \includegraphics[width=\linewidth]{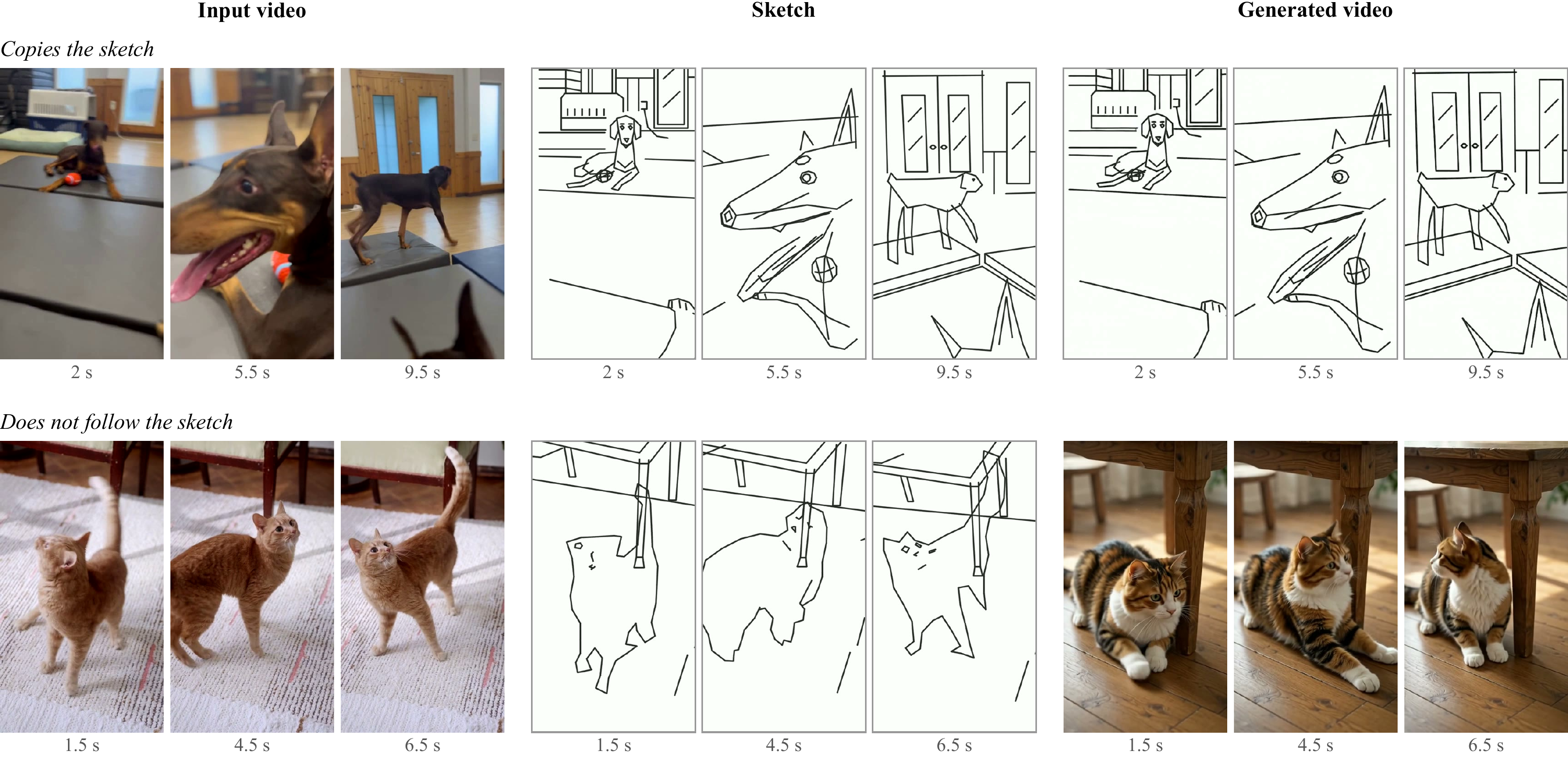}
  \caption{\textbf{Two failures of the generator with a sketch.}
  Top: the generator returns the sketch instead of a realistic video.
  Bottom: the sketch shows a cat standing under a table, but the generated cat lies on the floor.
  }
  \label{fig:failures}
  \vspace{-1em}
\end{figure*}

This section adds to the results in \cref{sec:results}. As in the main paper, DreamSim, LPIPS and DISTS measure appearance, and the RAFT flow error and tOF measure motion. Lower is closer to the input video for all five.

\subsection{Results on private clips}
\label{sec:appendix-perclip}
\Cref{tab:own} gives all results on our five private clips.
On each private clip, the set with the lowest DreamSim has both text and a frame, and the set with the lowest RAFT flow error has a drawing (a sketch or a 3D scene).
DISTS, the third appearance score, is in \cref{tab:own} for these clips and in \cref{tab:pikasav} for the SA-V clips.
Each score is from one generation per clip and set of inputs. For the SA-V clips, we report the mean over the 30 clips.

\subsection{Real video input as reference}
\label{sec:appendix-shift}
To obtain an additional reference score, we give Gemini Omni  the real video in place of the sketch, without an agent, and ask it to recreate the video.
The result is much closer than with our text, frame and sketch, but it is not an exact copy (\cref{tab:realinput}).
Gemini Omni refused one of the 30 public clips, so we compare on the other 29.

\subsection{More rounds}
\label{sec:appendix-search}
We test letting the agent make up to 30 video generations instead of three on our five private clips, with one run per clip (\cref{tab:search}). Scores with more generation rounds are slightly better than with three rounds.

\subsection{Additional video models}
\label{sec:appendix-pika}
In addition to Gemini Omni 1.2, we also tried the open-weight Pika H3 Flex~\cite{pika2026flex} model, which is built on MiniMax H3~\cite{minimax2026h3}.
We report scores in \cref{tab:pikasav}. With text only or a frame only, Omni has better scores, and with all three inputs, Pika does.
We observe qualitatively that sometimes Pika is better at following a sketch's timing on its own than Omni.

\subsection{Additional agents}
\label{sec:appendix-agents}
\Cref{tab:agentsown} compares three different agents on our five private clips, with the same instructions. Neon has the best appearance score with every set of inputs, but not always the best motion score.

\subsection{Sketches, three.js and Blender}
\label{sec:appendix-threejs}
\Cref{tab:threejs} compares sketches and three.js scenes on SA-V clips, and \cref{tab:own} adds Blender scenes on our private clips.
When the drawing is the only input, 3D scenes tend to have better motion.
three.js scenes have a lower RAFT flow error than sketches on the 15 SA-V clips with the most camera motion, and Blender scenes have the best motion scores on average on our private clips.
Once the agent adds text, sketches are slightly better than three.js scenes on SA-V clips.
\Cref{fig:drawingkinds} shows all three on the plaza clip, which has the most camera motion of our private clips.

\label{sec:appendix-blender}
When the agent also selects a frame, sketches have the best appearance scores on average.
The 3D renders can lead to differences in colors and surfaces compared to the frame, with the generated video taking on the blocky appearance of the render.
With Blender, we observe that the agent sometimes notices this and changes its strategy to render without color.

\subsection{Physics-IQ without the first frame}
\label{sec:appendix-physiq}
Physics-IQ tests whether generated videos follow the physics of real scenes (\cref{sec:worldmodeling}).
By default, our method does not give the generator the first frame of the video.
We add it in \cref{tab:physiq} only to match the benchmark, and here we report results with our default method (\cref{tab:physiqnoframe}).
Text alone then scores much lower, and all three inputs together score higher than any set that is given the first frame.

\subsection{Long videos}
\label{sec:appendix-long}
We reconstruct three videos of about 30\,s in chunks of 10\,s (\cref{sec:longvideos}). \Cref{tab:longvideos} gives their scores, and \cref{fig:longtake} shows the cable-car ride.
Text and a frame give the closest appearance, and adding a sketch to them lowers the flow error, most clearly on the horse video.

\subsection{Failure cases}
\label{sec:appendix-failures}
The generator sometimes returns the sketch as the video (\cref{fig:failures}, top). This is typically resolved by regenerating.
We observe that the video generator also fails to follow the sketch on some runs (\cref{fig:failures}, bottom).

On Physics-IQ, when a sketch was the only input, the agent sometimes wrote words into it, such as the colors of objects.
To keep the comparison between inputs fair, we added instructions to not do so and re-ran the benchmark before reporting final scores (\cref{sec:appendix-instructions}).

\section{Compression}
\label{sec:appendix-compression}
In \cref{sec:applications}, we treat the inputs that the agent writes as a compressed file of the video, and compare it with standard video codecs. Here, we give the settings, more results, and details of the user study.

\subsection{Sizes and codec settings}
\label{sec:appendix-sizes}
\Cref{tab:settings} lists the size of each input and the settings of each codec.
The generator does not accept a seed.

\begin{table}[t]
  \centering
  \caption{\textbf{File sizes and codec settings.} Mean size over the 30 SA-V clips, with each codec at its lowest quality.}
  \label{tab:settings}
  \footnotesize
  \setlength{\tabcolsep}{3pt}
  \begin{tabular}{@{}llr@{}}
    \toprule
    & Setting & KB \\
    \midrule
    Text & zlib & 4.0 \\
    Sketch & gzip & 9.5 \\
    Three.js scene & gzip & 8.8 \\
    Frame & JPEG 75 & 39.0 \\
    Frame, smaller & JPEG 10 & 10.5 \\
    \midrule
    H.264 & CRF 51 & 39.8 \\
    H.264 & 1\,kbit/s & 6.9 \\
    HEVC & CRF 51 & 25.8 \\
    AV1 & CRF 63 & 62.2 \\
    AV1 & 1\,kbit/s, QP 62--63 & 23.2 \\
    AV1 & half resolution, CRF 63 & 24.1 \\
    \bottomrule
  \end{tabular}
\end{table}

\emph{Size limit.}
By default, the agent may use at most 10\,KB for the prompt and the drawing together.
This prevents the agent from copying the whole video in the sketch.
Text prompts never reach the limit (at most 5.7\,KB on SA-V clips), but sketches often come close.
Without the limit, the agent makes much larger sketches (103\,KB on average in an early test on six clips), but the scores are similar.
Our method supports changing the limit freely.

\emph{Codecs.}
We use FFmpeg 9.0.2 with x264 and x265 at the medium preset and SVT-AV1 at preset 6.
For AV1 at half resolution, we upsample with a bicubic filter.
Sizes count only the compressed video, without the file container.

\emph{Matching file size.}
If a codec file at the lowest quality is smaller than ours, we raise the quality just enough to match or exceed our file size.
This takes a CRF of 45 or higher for HEVC, a QP of 54 or higher for AV1 at 1\,kbit/s, and a CRF of 60 or higher for AV1 at half resolution.

\subsection{Compression results}
\label{sec:appendix-bpp}
\begin{figure}[t]
  \centering
  \includegraphics[width=\linewidth]{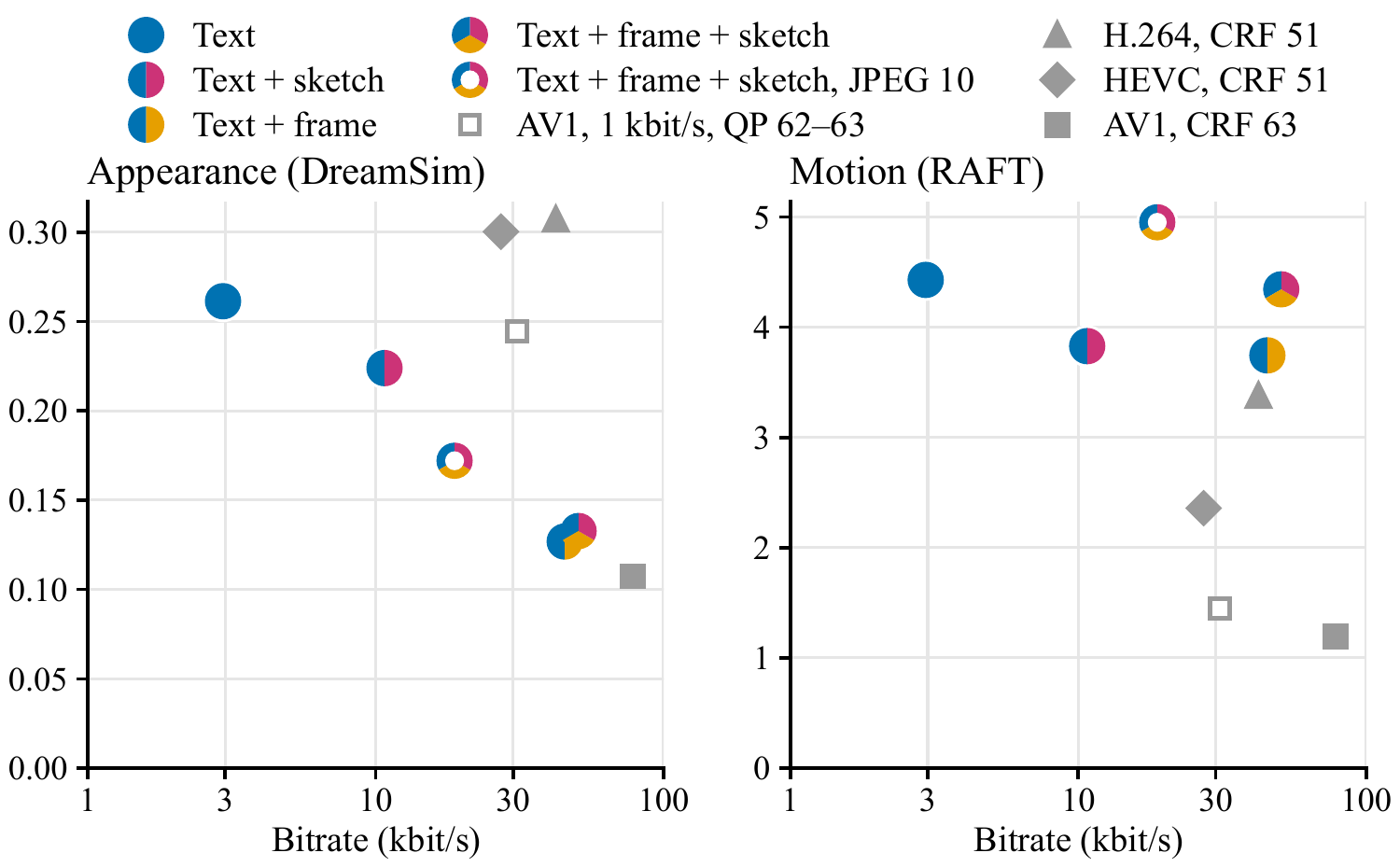}
  \caption{\textbf{Compression on our five private clips,} with the same marks as in \cref{fig:compression}. Lower is closer.
  }
  \label{fig:compressionown}
  \vspace{-1em}
\end{figure}

\Cref{fig:compressionown} shows bitrates and scores on our private clips as in \cref{fig:compression}. Similar to SA-V clips, our videos are closer in appearance than HEVC and H.264, while the codecs are closer in motion.

\begin{figure*}[t]
  \centering
  \includegraphics[width=\linewidth]{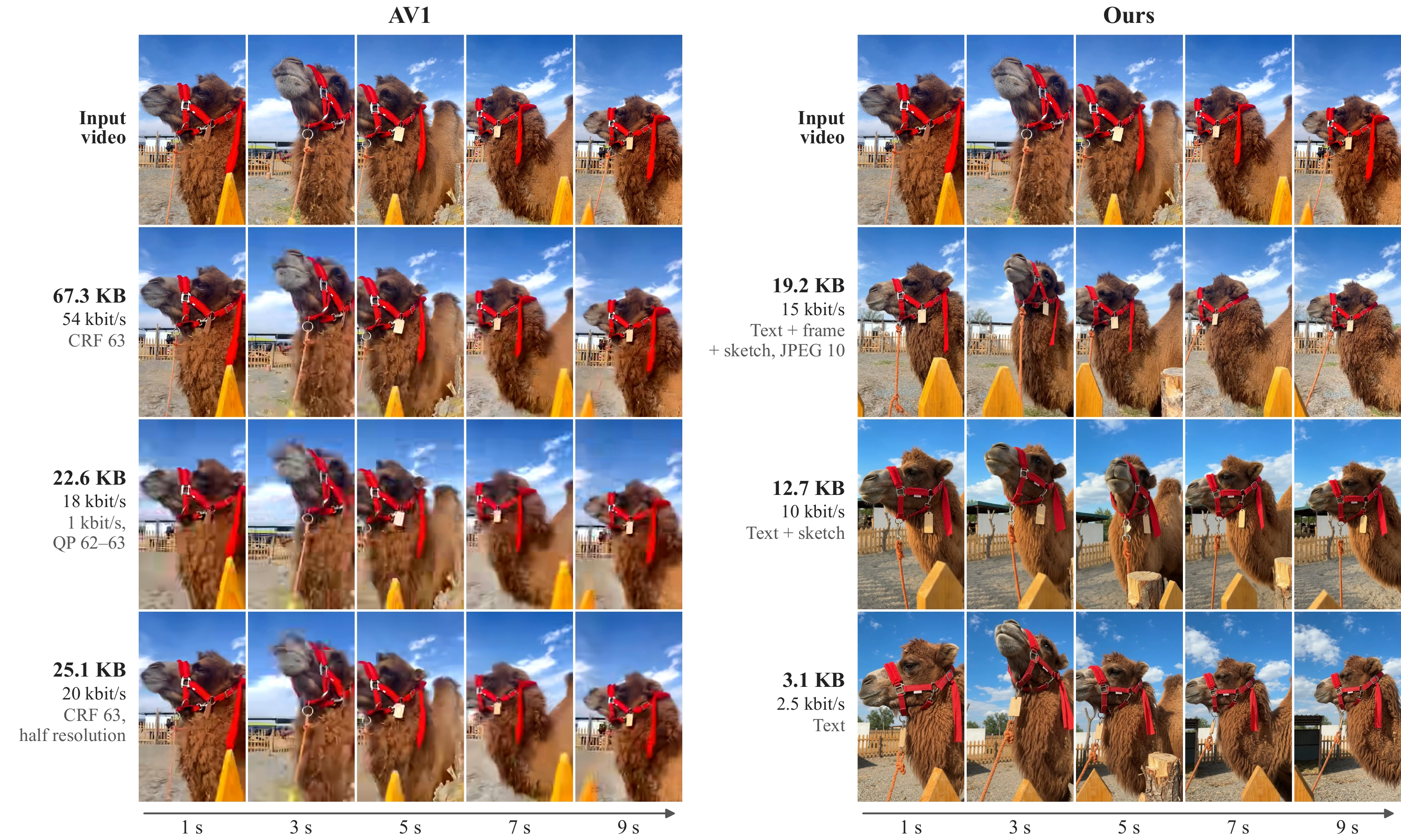}
  \caption{\textbf{At low bitrates, AV1 also becomes blurry, while our videos stay sharp but do not always match the input video.}
  Left: AV1 at its lowest quality, and with two strategies for smaller files (\cref{sec:appendix-sizes}). Right: our videos from different inputs.}
  \label{fig:ladder}
\end{figure*}

\Cref{tab:bpp} gives the numbers used in \cref{fig:compression}, with sizes also in bits per pixel, and adds results with a three.js scene in place of a sketch. Sketches and three.js scenes have similar sizes, and appearance is slightly closer with sketches.
\begin{table}[t]
  \centering
  \caption{\textbf{Sizes in bits per pixel.} Mean over the 30 SA-V clips, $\pm$ the standard error. Lower is closer for the scores.}
  \label{tab:bpp}
  \scriptsize
  \setlength{\tabcolsep}{2.1pt}
  \begin{tabular}{@{}lrrccc@{}}
    \toprule
    & & bpp & & & \\
    Inputs & KB & ($10^{-3}$) & DreamSim $\downarrow$ & RAFT $\downarrow$ & tOF $\downarrow$ \\
    \midrule
    AV1, CRF 63 & 62.2 & 9.00 & 0.089{\tiny${\pm}$0.007} & 1.70{\tiny${\pm}$0.30} & 1.47{\tiny${\pm}$0.22} \\
AV1, 1\,kbit/s, QP 62--63 & 23.2 & 3.35 & 0.267{\tiny${\pm}$0.010} & 2.14{\tiny${\pm}$0.33} & 2.08{\tiny${\pm}$0.29} \\
AV1, half resolution, CRF 60--63 & 25.3 & 3.65 & 0.168{\tiny${\pm}$0.012} & 2.00{\tiny${\pm}$0.33} & 2.00{\tiny${\pm}$0.31} \\
HEVC, CRF 51 & 25.8 & 3.74 & 0.306{\tiny${\pm}$0.011} & 3.06{\tiny${\pm}$0.51} & 2.34{\tiny${\pm}$0.34} \\
H.264, CRF 51 & 39.8 & 5.76 & 0.298{\tiny${\pm}$0.011} & 4.68{\tiny${\pm}$0.76} & 2.75{\tiny${\pm}$0.40} \\
H.264, 1\,kbit/s & 6.9 & 1.00 & 0.883{\tiny${\pm}$0.011} & 9.49{\tiny${\pm}$1.00} & 3.07{\tiny${\pm}$0.46} \\
\midrule
Text & 4.0 & 0.57 & 0.271{\tiny${\pm}$0.009} & 5.18{\tiny${\pm}$0.86} & 3.62{\tiny${\pm}$0.47} \\
Text + sketch & 13.4 & 1.94 & 0.253{\tiny${\pm}$0.010} & 4.70{\tiny${\pm}$0.87} & 3.27{\tiny${\pm}$0.47} \\
Text + frame, JPEG 10 & 14.5 & 2.09 & 0.200{\tiny${\pm}$0.011} & 5.18{\tiny${\pm}$0.84} & 3.63{\tiny${\pm}$0.45} \\
Text + frame, JPEG 20 & 19.6 & 2.84 & 0.190{\tiny${\pm}$0.013} & 5.22{\tiny${\pm}$0.84} & 3.66{\tiny${\pm}$0.48} \\
Text + frame & 42.9 & 6.20 & 0.184{\tiny${\pm}$0.013} & 5.42{\tiny${\pm}$0.90} & 3.70{\tiny${\pm}$0.48} \\
Text + frame + sketch, JPEG 10 & 19.9 & 2.88 & 0.187{\tiny${\pm}$0.011} & 5.17{\tiny${\pm}$0.88} & 3.49{\tiny${\pm}$0.47} \\
Text + frame + sketch, JPEG 20 & 25.3 & 3.65 & 0.168{\tiny${\pm}$0.013} & 5.01{\tiny${\pm}$0.96} & 3.32{\tiny${\pm}$0.51} \\
Text + frame + sketch & 49.3 & 7.14 & 0.159{\tiny${\pm}$0.014} & 5.02{\tiny${\pm}$0.97} & 3.37{\tiny${\pm}$0.50} \\
\midrule
Text + three.js & 12.7 & 1.84 & 0.279{\tiny${\pm}$0.011} & 4.86{\tiny${\pm}$0.96} & 3.53{\tiny${\pm}$0.52} \\
Text + frame + three.js & 49.4 & 7.15 & 0.176{\tiny${\pm}$0.013} & 4.87{\tiny${\pm}$0.89} & 3.40{\tiny${\pm}$0.50} \\
 
    \bottomrule
  \end{tabular}
\end{table}
\label{sec:appendix-allsettings}
\Cref{fig:ladder} qualitatively compares AV1 with our method on one clip. AV1 keeps the camel's pose and the background, but the fur and the head become blurry, most visibly in the two smaller files.
Our videos stay sharp, but some details differ from the input video.
With a frame, the camel and the background look similar to the input, but the fence posts are in different places. Without a frame, the background also changes.

\subsection{User study}
\label{sec:appendix-people}

For each pair of compressed videos, one from our method and one from a codec, we ask participants ``Which video is closer to the reference video?'' and ``Which video's motion is more similar to the motion of the reference video?''
The reference is the real video.
For motion, we add ``Do not focus on their appearance or style, compare their motion,'' as in MotionDirector~\cite{zhao2023motiondirector}.
For each pair and question, we collect 20 answers to determine a win rate.
We collect the answers through Rapidata~\cite{rapidata2026}, a crowdsourcing platform. In total, 2{,}925 adult participants give 4{,}200 answers. Participant data is anonymized.

\Cref{tab:compression} gives the results, and \cref{tab:own} those for each private clip. Participants choose our videos more often than HEVC, and about as often as AV1.
The answers vary between clips. For example, most participants choose the codecs for motion on the wheel, but not on the waves.
The 95\% bootstrap intervals over the SA-V clips are at most about $\pm$7 points.

\section{Cost, licenses and AI assistants}
\label{sec:appendix-other}

\subsection{Compute and cost}
\label{sec:appendix-cost}
Reconstructing a 10\,s clip with one set of inputs costs about \$3.50 in API calls with Gemini 4 Neon, including three calls to Omni.
In total, we spent less than \$15{,}000 on API calls, including development.
The agents ran on CPU machines, and we used NVIDIA A100 GPUs for scoring and for generation with Pika H3 Flex.

\subsection{Licenses}
\label{sec:appendix-licenses}
SA-V~\cite{ravi2024sam2}, Physics-IQ~\cite{motamed2025physicsiq} and Walking Tours~\cite{venkataramanan2024walkingtours} are released under CC BY 4.0, and the horse video, \href{https://www.pexels.com/video/video-of-a-running-horse-7030396/}{``Video of a Running Horse''} by Joshua Woroniecki, under the Pexels License~\cite{pexels7030396}.
We use the Gemini and Omni models under the Gemini API terms of service, and MiniMax H3 and Pika H3 Flex under the MiniMax H3 Community License.

\subsection{Use of AI assistants}
\label{sec:appendix-assistants}
Claude Opus 5.5, Claude Opus 5.6 and GPT-6.2 Sol assisted our work, with code for the experiments and figures and with drafting and editing the text.
They are separate from the agents that we study.
The authors are responsible for all of the paper's content.

\section{The agent's instructions}
\label{sec:appendix-instructions}

Each run starts in a new container, where the agent can only access the files for that run.
The container has Python with OpenCV, FFmpeg, and our scripts to render drawings and call the video generator.
We instruct the agent to call the video generator only through our script, which checks the size limit and the number of generations.

The agent receives these instructions for a run with all three inputs on a portrait clip.

\begin{lstlisting}
# Rebuild a real video with Gemini Omni

Your goal: make Gemini Omni 1.2 Flash generate a video that matches `real.mp4` as closely as you can.

## The clip

`real.mp4`: 360×640, 24 fps, 240 frames (10.00 s). Every frame is in `frames/` (`00000.png` …).

## What the model gets

Your prompt, one frame of the clip that you pick each round, and your drawing.

## A round

1. Make a folder `round-1/` (then `round-2/`, `round-3/`) and put your package in it (below).
2. Run `python generate.py round-1`. It waits for Omni (a few minutes), then writes to `round-1/out/`:
   - `gen.mp4`: Omni's video, cut to the clip's 240 frames;
   - `side_by_side.mp4`: real on the left, generated on the right;
   - `sheet.png`: real frames (top row) over generated frames (bottom row) at six times;
   - `omni.log`: the call's log.
3. Compare the generated video with the real one, revise the package, and run the next round.

You have **3 generations**. A fourth is refused. A round that is refused or fails (an error, no video) does not
count, and `generate.py` says why.

## Judging your rounds

You judge each round yourself. Compare `gen.mp4` with `real.mp4`. After each round, write
`round-N/review.md`: how the generated video differs from the real one, most important first, and what already
matches. Base the next round and your final choice on these reviews.

## Finish

Write `final.txt`: the round you submit (for example `round-2`), then two or three sentences on why, and what is
still wrong. Then stop.

## Looking at videos

You can view MP4, PNG and JPG files. To look at frames, you can also extract them (ffmpeg or OpenCV are installed)
or view `sheet.png`.

## Rules

- Call Omni only through `generate.py`. Do not call Omni or any other Google API yourself.
- Work only in this folder; keep your scripts and notes here too.
- Commands can be slow in this container. Run each command in the foreground with a wait long enough for it to
  finish, and do not call another tool while a command is still running in the background.
- Run round 1 within the first 15 minutes. The hard limit is 45.0 minutes.

## Your package

- `round-N/package.json`: your drawing, a set of lines, each moving over time. Each line in `entries` is
  `{"id": <n>, "keys": [[t, [[x, y], ...]], ...]}`: its points at a few times `t` (seconds; the same number of points
  at every key; `[x, y]` in pixels of the 360×640 frame), drawn from the first key to the last.
- `generate.py` renders your package to `round-N/drawing.mp4` (black lines on white) and gives it to the model as
  `<VIDEO_0>`. To see it before a round: `python draw.py render frame0.png round-N/package.json round-N/drawing.mp4
  --frames 240` (`frame0.png` gives only the size).
- `round-N/frame.txt`: one frame of the clip, any frame in `frames/`, frame 0 included: its number (for example `96`
  for `frames/00096.png`). The model gets that whole frame. `generate.py` refuses a round without it.
  The frame is given as `<IMAGE_REF_0>`, a reference image.
  `generate.py` puts one sentence before your prompt to say which frame it is: "`<IMAGE_REF_0>` is the real frame at
  5.50 s of this video." (for frame 132). It does not count toward a word limit.
  The frame is sent as a JPEG (full size, 360×640, quality 75). `generate.py` saves it as `round-N/frame.jpg`: that file is exactly what
  the model gets.
- `round-N/prompt.txt`: your prompt.
- Everything you write (your prompt and any drawing files) must fit in 10 KB (10,000 bytes) compressed in all: `prompt.txt` at zlib level 9 plus each drawing file at gzip level 9. The picked frame is sent whole and does not count.
  A bigger package is refused. To check a round: `python3 -c 'import sys, zlib, gzip, pathlib; d = pathlib.Path(sys.argv[1]); print(sum(len((zlib if f.name == "prompt.txt" else gzip).compress(f.read_bytes(), 9)) for f in d.iterdir() if f.name in ("prompt.txt", "package.json", "scene.html", "drawing.html")))' round-N`
\end{lstlisting}

Instructions for other sets of inputs differ only in the parts shown below.

\needspace{8\baselineskip}
\paragraph{Text.}\mbox{}
\begin{lstlisting}
## What the model gets

Your prompt. No image is sent with any call.

## Your package

- `round-N/prompt.txt`: your prompt.
\end{lstlisting}

\needspace{8\baselineskip}
\paragraph{Frame.}\mbox{}
\begin{lstlisting}
## What the model gets

A fixed text (below) and one frame of the clip that you pick each round.

## Your package

- `round-N/frame.txt`: one frame of the clip, any frame in `frames/`, frame 0 included: its number (for example `96`
  for `frames/00096.png`). The model gets that whole frame. `generate.py` refuses a round without it.
  Frame 0 is given as `<FIRST_FRAME>`: the video starts from it. Any other frame is given as `<IMAGE_REF_0>`, a
  reference image.
  The frame is sent as a JPEG (full size, 360×640, quality 75). `generate.py` saves it as `round-N/frame.jpg`: that file is exactly what
  the model gets.
- No prompt: you write none. Every call gets this text: `<IMAGE_REF_0> is the real frame at T s of this video. Recreate the video.`. A `prompt.txt` is ignored.
  T is the time of the frame you pick (its number / 24, for example 5.50 for frame 132). For frame 0 the text is
  `<FIRST_FRAME> is the real frame at 0.00 s of this video. Recreate the video.`
\end{lstlisting}

\needspace{8\baselineskip}
\paragraph{Sketch.}\mbox{}
\begin{lstlisting}
## What the model gets

A fixed text (below) and your drawing. No image from the clip is sent.

## Your package

- `round-N/package.json`: your drawing, a set of lines, each moving over time. Each line in `entries` is
  `{"id": <n>, "keys": [[t, [[x, y], ...]], ...]}`: its points at a few times `t` (seconds; the same number of points
  at every key; `[x, y]` in pixels of the 360×640 frame), drawn from the first key to the last.
- `generate.py` renders your package to `round-N/drawing.mp4` (black lines on white) and gives it to the model as
  `<VIDEO_0>`. To see it before a round: `python draw.py render frame0.png round-N/package.json round-N/drawing.mp4
  --frames 240` (`frame0.png` gives only the size).
- No prompt: you write none. Every call gets this text: `<VIDEO_0> is a drawing of this video. Recreate the video as real footage.`. A `prompt.txt` is ignored.
\end{lstlisting}
We noticed on Physics-IQ that words can leak into the sketch (\cref{sec:appendix-failures}), so for these and a few other runs we added:
``Draw only what the video shows. Do not write words or labels in the drawing that are not in the video.''

\needspace{8\baselineskip}
\paragraph{Three.js scene.}\mbox{}
\begin{lstlisting}
## What the model gets

A fixed text (below) and your drawing. No image from the clip is sent.

## Your package

- `round-N/scene.html`: one three.js page that imports three.js from `/opt/render/three.module.js` (r160) and
  defines `window.drawFrame(t)`, rendering the frame at `t` seconds synchronously into its first `<canvas>`.
  Rendering is software WebGL: keep the geometry small. No pixels from the clip (no frames as textures).
- `round-N/drawing.mp4`: its render, 360×640, 24 fps, 240 frames:
  `render-html round-N/scene.html round-N/drawing.mp4 --seconds 10 --size 360x640`. It is given
  to the model as `<VIDEO_0>`.
- No prompt: you write none. Every call gets this text: `<VIDEO_0> is a drawing of this video. Recreate the video as real footage.`. A `prompt.txt` is ignored.
\end{lstlisting}

\needspace{8\baselineskip}
\paragraph{Blender scene.}\mbox{}
\begin{lstlisting}
## What the model gets

A fixed text (below) and your drawing. No image from the clip is sent.

## Your package

- `round-N/scene.py`: one Blender 5 Python script (`bpy`) that builds the whole scene from an empty file: objects,
  materials, lights, the camera (set `bpy.context.scene.camera`) and how they move (keyframes or drivers; frame f + 1
  is at f / 24 s). The size, frame rate and frame range are set after it runs; the render engine is your choice. No
  pixels from the clip (no images or movies loaded from files).
- Blender is not installed in your shell: a live Blender runs for you through the `blender` MCP tools.
  `execute_blender_code` runs bpy code in a scene that stays between calls, `render_still` renders one frame and shows
  it to you, and `render_drawing` renders `round-N/scene.py` in a fresh Blender to `round-N/drawing.mp4`
  (360×640, 24 fps, 240 frames; about a minute).
- `round-N/drawing.mp4` is given to the model as `<VIDEO_0>`. The harness renders it again from `scene.py` before
  each call.
- Draw only what the video shows. Do not write words or labels in the drawing that are not in the video.
- No prompt: you write none. Every call gets this text: `<VIDEO_0> is a drawing of this video. Recreate the video as real footage.`. A `prompt.txt` is ignored.
\end{lstlisting}

When the clip is one chunk of a longer video, the instructions add that the last generated frame of the chunk before it is given to the generator.
On Physics-IQ with the first frame given, they add that the generator also receives the first frame of the clip.

\end{document}